%% file: acl_latex.tex
\documentclass[11pt]{article}

\usepackage[final]{acl}

\usepackage{times}
\usepackage{latexsym}

\usepackage[T1]{fontenc}

\usepackage[utf8]{inputenc}

\usepackage{microtype}

\usepackage{inconsolata}

\usepackage{graphicx}
\usepackage{booktabs}
\usepackage{tabularx}
\usepackage{tikz}
\usepackage{xcolor}
\usepackage{colortbl}
\newcolumntype{Y}{>{\raggedleft\arraybackslash}X}
\newcolumntype{L}[1]{>{\raggedright\arraybackslash}p{#1}}
\usepackage{subcaption}
\usepackage{enumitem}
\usepackage{pgfplots}
\pgfplotsset{compat=1.18}
\definecolor{whitesmoke}{RGB}{233,233,233}
\definecolor{lightblue}{RGB}{235,245,255}
\definecolor{promptvar}{RGB}{0,90,160}
\definecolor{diffhighlight}{HTML}{fbc6d4}
\definecolor{difftoktext}{HTML}{8f0a2e}
\definecolor{sentencebg}{HTML}{efefef}
\newcommand{\promptvar}[1]{\textcolor{promptvar}{\textbf{\texttt{\{#1\}}}}}
\newcommand{\difftok}[1]{\begingroup\setlength{\fboxsep}{1pt}\colorbox{diffhighlight}{\textcolor{difftoktext}{#1}}\endgroup}
\newcommand{\difftokg}[2]{\begingroup\setlength{\fboxsep}{1pt}%
  \colorbox{diffhighlight!#1!white}{\textcolor{difftoktext}{#2}}\endgroup}
\newcommand{\diffsent}[1]{\begingroup\setlength{\fboxsep}{2pt}\colorbox{sentencebg}{\textit{#1}}\endgroup}
\newenvironment{promptbox}
  {\begin{quote}\small\ttfamily\raggedright
   \setlength{\parindent}{0pt}\setlength{\parskip}{0.5\baselineskip}}
  {\end{quote}}
\usepackage{multirow}
\usepackage[T2A,T1]{fontenc}   
\newcommand{\cyr}[1]{{\fontencoding{T2A}\selectfont #1}}

\newcommand{\resourcelink}[2]{%
    \begingroup
    \def\UrlFont{\footnotesize\ttfamily}%
    \href{#1}{\nolinkurl{#2}}%
    \endgroup
}

\newcommand{\ExternalLink}{%
    \tikz[x=1.2ex, y=1.2ex, baseline=-0.05ex]{%
        \begin{scope}[x=1ex, y=1ex]
            \clip (-0.1,-0.1)
                --++ (-0, 1.2)
                --++ (0.6, 0)
                --++ (0, -0.6)
                --++ (0.6, 0)
                --++ (0, -1);
            \path[draw,
                line width = 0.5,
                rounded corners=0.5]
                (0,0) rectangle (1,1);
        \end{scope}
        \path[draw, line width = 0.5] (0.5, 0.5)
            -- (1, 1);
        \path[draw, line width = 0.5] (0.6, 1)
            -- (1, 1) -- (1, 0.6);
        }
    }

\title{SensiDiff:\\ Distilling Structured Text Comparison into Encoder Models}

\author{Jannis Vamvas \quad Michelle Wastl \quad Rico Sennrich
\vspace{0.1cm}\\
 Department of Computational Linguistics, University of Zurich\\
\texttt{\{jannisnikos.vamvas,michelle.wastl,rico.sennrich\}@uzh.ch}
}

\begin{document}
\maketitle
\begin{abstract}
Recent LLMs can compare and annotate different language versions of a text with high accuracy – our evaluation shows that they can predict a \textit{diff}-like data structure that visualizes differences between cross-lingual text versions.
However, this process is too slow for real-time applications, which motivates distillation into a more efficient architecture.
This paper presents a family of encoder models trained on LLM-annotated sentence pairs between English and 42 other languages.
We first distill these annotations into the encoder, then fine-tune on in-domain labels.
Experiments on two text domains show that this two-stage training improves downstream accuracy and enables cross-lingual transfer.
Overall, the best encoder model reaches 86\%–96\% of the LLM teacher's accuracy.
However, transfer between domains remains a challenge for encoder models.
\end{abstract}

\vspace{0.5em}
{\centering
\renewcommand{\arraystretch}{1.35}
\begin{tabular}{@{}c@{\hspace{0.45em}}l@{\hspace{0.6em}}l@{}}
\raisebox{-0.15em}{\includegraphics[height=0.95em]{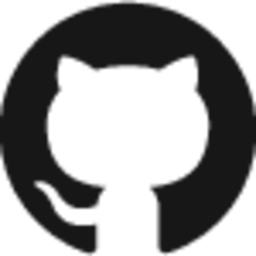}} & Code: & \resourcelink{https://github.com/ZurichNLP/sensidiff}{github.com/ZurichNLP/sensidiff} \\
\raisebox{-0.15em}{\includegraphics[height=0.95em]{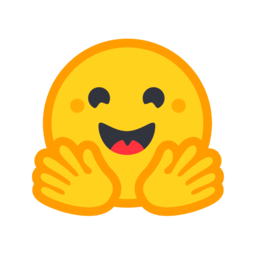}} & Model: & \resourcelink{https://hf.co/ZurichNLP/sensidiff-base}{hf.co/ZurichNLP/sensidiff-base} \\
\end{tabular}\par}
\vspace{0.4em}

\section{Introduction}
Structured text comparison often involves identifying divergent spans of tokens – e.g., a date that differs between two versions of a text, or a sentence present in only one version.
Performing such a comparison \textit{across languages} has proven difficult for NLP systems~\cite{briakou-carpuat-2020-detecting,vamvas-sennrich-2023-towards,rodriguez-etal-2024-x,wastl-etal-2026-swissgov}.

\begin{figure}
    \centering
    \includegraphics[width=\columnwidth]{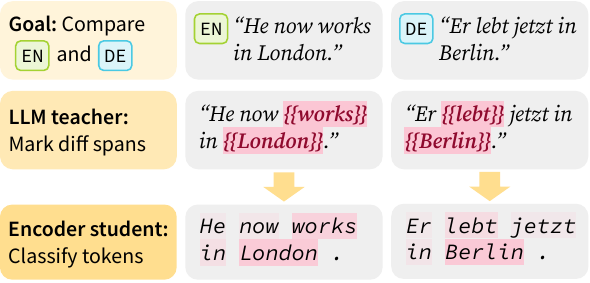}
    \caption{Given a cross-lingual text pair (e.g., a sentence in English and German), encoder models can efficiently predict tokens that establish semantic differences between the two texts, by learning from LLM annotations.}
    \label{fig:figure1}
\end{figure}

In this paper, we start by evaluating recent LLMs on two benchmarks: a version of the Dissimilar Span Detection (DSD) benchmark~\cite{lozano-etal-2026-explainable} that we extend to a cross-lingual setting using machine translation, and SwissGov-RSD~\cite{wastl-etal-2026-swissgov}, which compares webpages in German, French and Italian to their English version.
We find that recent LLMs perform well on both.
However, LLMs typically need to repeat the input text in their response to make a prediction~(Figure~\ref{fig:figure1}), making them prohibitively slow for real-time applications.
This motivates distilling their annotations into smaller encoder models such as \mbox{mmBERT}~\cite{pmlr-v306-marone26a}, which need only one forward pass per text to predict labels.
We find that an encoder model trained in this way preserves 86\%–96\% of the teacher LLM's accuracy, while speeding up prediction roughly by a factor of~55.

For distillation, we use comparable text pairs from 43 language versions of Wikipedia~\cite{schwenk-etal-2021-wikimatrix}, and find that the resulting models generalize to a set of additional languages, as well.
Encoder training therefore has two stages: (1)~distillation on general-domain Wikipedia data, then (2)~fine-tuning on labeled in-domain data.
While distillation on Wikipedia data cannot completely replace fine-tuning on in-domain data, it renders encoders more robust base models, compared to direct fine-tuning on in-domain data.

In summary, this paper makes the following contributions:
\begin{enumerate}[nosep,topsep=-\parskip]
 \item We evaluate state-of-the-art LLMs, including open and closed models, on structured text comparison across languages, showing that they perform strongly on two benchmarks.
 \item We compare several encoder training strategies, including distillation from multilingual LLM annotations, on two benchmarks and (machine-translated) text in~54 languages.
 \item We release \textbf{SensiDiff}, a family of encoder-based models that we distilled from LLM-annotated data.
\end{enumerate}

\section{Background}

\subsection{Task Definition}
Given a pair of texts, the task is to predict a numerical label for each token.
The label expresses the degree to which the token contributes to a semantic difference between the two texts.
In the monolingual case, comparing \diffsent{``He now works in London''} to \diffsent{``He now lives in Berlin''} should produce the prediction \diffsent{``He now \difftok{works} in \difftok{London}''} and \diffsent{``He now \difftok{lives} in \difftok{Berlin}''}.
While a standard \texttt{diff} tool could handle this example, a deeper, semantic analysis is necessary when the texts use different phrasing or structure, or are written in two different languages. Figure~\ref{fig:figure1} shows such an example, where the second text is in German.

When labels are binary, as in a classical \texttt{diff}, the task is also known as Dissimilar Span Detection~\cite{lozano-etal-2026-explainable}; other work has used a more graded scale (e.g., 0–5) to measure fine-grained (dis)similarity between tokens in a text pair~\cite{lopez-gazpio-et-al-ists-2017,wastl-etal-2026-swissgov}.

\begin{table*}[t]
\centering
\input{include/results_dsd}
\caption{Test results on \textbf{DSD}, and \textbf{X-DSD}, a version that we machine-translated into non-English languages. English–XX results are reported as averages over language-resource groups;
``zero-shot'' means that these languages were not included in the distillation step.
We report confidence intervals based on bootstrap resampling over samples.
 \colorbox{whitesmoke}{\textdagger} marks the LLM we use as the teacher in the experiments.
}
\label{tab:results-dsd}
\end{table*}

\begin{table*}[t]
\centering
\input{include/results_swissgov}
\caption{Test results on the \textbf{SwissGov-RSD benchmark}. We report Spearman correlation to token-level gold labels and report confidence intervals based on bootstrap resampling over tokens.
 \colorbox{whitesmoke}{\textdagger} marks the LLM we use as the teacher in the experiments.}
\label{tab:results-swissgov}
\end{table*}

\subsection{Prior Approaches}
Prior work on structured text comparison has used unsupervised methods~\cite{vamvas-sennrich-2023-towards,lozano-etal-2026-explainable}, fine-tuned encoder models~\cite{briakou-carpuat-2020-detecting,wastl-etal-2026-swissgov,lozano-etal-2026-explainable}, or LLM prompting, and similar approaches have been explored for fine-grained machine translation evaluation~\cite{kocmi-federmann-2023-gemba,fernandes-etal-2023-devil,guerreiro-etal-2024-xcomet,yeom-etal-2025-tagged,juraska-etal-2025-metricx,almaghout-etal-2026-large}.
Unsupervised approaches avoid overfitting to a specific domain but have a performance ceiling that limits their practical use.
\citet{wastl-etal-2026-swissgov} found that encoders fine-tuned on synthetic, sentence-level examples transfer poorly to naturalistic, document-level data.

\citet{lozano-etal-2026-explainable} found that a few-shot prompting approach – instructing the LLM to repeat the text while wrapping relevant spans in special tokens~\cite{athiwaratkun-etal-2020-augmented,wang-etal-2025-gpt} – outperformed a fine-tuned encoder model.
We adopt this approach as well, but apply it to cross-lingual text comparison.

\section{Experimental Setup}

\subsection{Evaluation Benchmarks}
\textbf{DSD}~\cite{lozano-etal-2026-explainable} is a human-verified, originally monolingual benchmark for Dissimilar Span Detection that compares pairs of English sentences.
To enable cross-lingual evaluation, we follow an approach by~\citet{vamvas-sennrich-2023-towards} and machine-translate the sentences into 54 other languages, creating a cross-lingual version that we call \textbf{X-DSD}~(see Appendix~\ref{app:x-ssd}).
Crucially, the annotations remain on the English side only, and the translations merely serve as context for labeling the English side.
Following~\citet{lozano-etal-2026-explainable}, we align predicted spans with reference spans and report unigram F1 averaged first within each sentence and then across evaluated sentences.

\textbf{SwissGov-RSD}~\cite{wastl-etal-2026-swissgov} is a human-annotated benchmark for Recognizing Semantic Differences (RSD) based on documents from a multilingual government website, covering English--German, English--French, and English--Italian.
Following the original paper, we report Spearman correlation with token-level gold labels.

\subsection{LLMs}
We select open and proprietary models from different vendors: Gemma 4 31B IT~\cite{gemmateam2026gemma4technicalreport}, DeepSeek V4 Flash~\cite{deepseekai2026deepseekv4highlyefficientmilliontoken}, Gemini 3.6 Flash~\cite{deepmind2026gemini36flash}, and GPT 5.6 Terra~\cite{openai2026gpt56terra}, with a variety of reasoning levels.
For distillation, we use GPT 5.6 Terra with no reasoning as the teacher, since it offers the best trade-off between annotation quality and cost.

Following \citet{lozano-etal-2026-explainable}, we instruct the LLM to repeat the text to be labeled and to wrap dissimilar spans in \{\{ ... \}\}.\footnote{All LLMs we tested were able to successfully repeat the input verbatim (<1\% failure rate).}
The full prompts we use are listed in Appendix~\ref{app:prompts}.

\subsection{Encoder Models}

\begin{table*}[t]
\centering
\input{include/results_cross_domain}
\caption{Cross-domain test results for mmBERT-base. Fine-tuning on another domain yields lower cross-domain scores than directly using the model after the distillation step without any fine-tuning.}
\label{tab:results-cross-domain}
\end{table*}

We train encoders in two stages. Stage~1 distills LLM annotations of general-domain WikiMatrix sentence pairs into the encoder~(Section~\ref{sec:distillation}). Stage~2 fine-tunes on in-domain labeled data, separately per benchmark, starting either from the original pretrained encoder or from the distilled checkpoint.

We experiment with mmBERT~\cite{pmlr-v306-marone26a}, which was pretrained with masked language modeling on text in over 1,800 languages.
It offers two sizes, which we both fine-tune and evaluate: mmBERT-small (140M parameters) and mmBERT-base (307M parameters).
In addition, we test XLM-R base (270M parameters; \citealp{conneau-etal-2020-unsupervised}), but only evaluate it on DSD/X-DSD, since the document pairs from SwissGov-RSD do not fit into the context window of XLM-R.
Following \citet{wastl-etal-2026-swissgov}, we fine-tune with a token regression head, minimizing binary cross-entropy.
Fine-tuning hyperparameters are selected on held-out validation sets~(Appendix~\ref{app:finetuning-hyperparams}).

Furthermore, we compare two ways of training and applying the encoder: with \textit{two-sided} prediction, the model is trained to predict labels for the tokens of both texts at once; with \textit{one-sided} prediction, it is trained to predict labels for one of the two texts only, and the pair needs to be encoded twice, in both orders, to label both sides.
We use one-sided prediction in the main experiments; for our strongest encoder, distilled mmBERT-base, it scores higher than two-sided prediction on all three test sets~(Appendix~\ref{app:one-vs-two-sided}).
We query the LLMs in the same way, using two queries per text pair, one per direction.

Finally, we report results for an unsupervised approach that uses the hidden states of a pre-trained encoder such as Qwen3-Embedding~\cite{zhang2025qwen3embeddingadvancingtext} to compute a document-level word alignment between the two texts (``\mbox{DiffAlign}''~\citealp{vamvas-sennrich-2023-towards} in combination with ``\mbox{CTFAlign}''~\citealp{wastl-etal-2026-scaling}; henceforth, ``\mbox{DiffAlign}\textsubscript{CTF}''); see Appendix~\ref{app:diffalign} for details.

\subsection{Distillation Approach}
\label{sec:distillation}
To distill an LLM into an encoder, we use the LLM predictions as binary token-level labels.
This requires a large amount of \textit{comparable} text that is not necessarily designed to be parallel, but thematically related or similar in structure.

Specifically, we train on sentence pairs from WikiMatrix~\cite{schwenk-etal-2021-wikimatrix}, a dataset that was originally created by mining parallel sentences from Wikipedia text in 85 languages.
WikiMatrix contains many sentence pairs that are not perfectly parallel – e.g., \citet{kreutzer-etal-2022-quality} found that 47\% of samples for 20 audited languages were not proper translations of each other, and \citet{briakou-carpuat-2020-detecting} previously used the dataset as a case study for semantic divergences in parallel text.
Such imperfections mean that mined corpora naturally contain the divergences we want the LLM to detect.
We select 42 non-English languages~(Table~\ref{tab:wikimatrix-stats}), restrict the dataset to parallel sentences where one side is English, and annotate 1000 sentence pairs per language using GPT 5.6 Terra.
Filtering and sampling details, as well as distillation hyperparameters, are given in Appendices~\ref{app:wikimatrix-preprocessing} and~\ref{app:distillation-hyperparams}.
To assess annotation quality, we manually inspected a random sample of 100 English–German sentence pairs from the WikiMatrix distillation data. Of these, 61 had correct annotations, 31 had partially correct annotations, and 8 had no useful annotations. This suggests that the teacher annotations provide useful, albeit imperfect, supervision for distillation. Representative examples are presented in Appendix~\ref{app:wikimatrix-examples}.

\section{Results}
Table~\ref{tab:results-dsd} and Table~\ref{tab:results-swissgov} show results on DSD/X-DSD and SwissGov-RSD, respectively; Appendix~\ref{app:quali} additionally reports a qualitative analysis of predictions on DSD/X-DSD.

\paragraph{LLMs achieve high accuracy through few-shot prompting.}
The LLMs generally outperform the encoder-based approaches, even when the latter are fine-tuned on in-domain data.
On the sentence-level DSD/X-DSD benchmark, reasoning is not beneficial: models with no or minimal reasoning match or outperform their reasoning counterparts.
On the document-level SwissGov-RSD benchmark, the picture is reversed, and high reasoning improves the mean score by 5 to 8 points, suggesting that reasoning helps in the more difficult, document-level task.

\paragraph{Distillation from LLMs on WikiMatrix improves encoder models.}
On DSD/X-DSD, the distilled encoders outperform their non-distilled versions by a large margin once subsequently fine-tuned on in-domain data.
Interestingly, the effect also transfers to languages unseen during distillation, improving mmBERT-small by 8.4 F1 points on average.
Distillation also improves SwissGov-RSD performance, especially for mmBERT-small.
Paired bootstrap tests show statistically significant improvements from distillation in 22 of the 23 pairwise comparisons in Tables~\ref{tab:results-dsd} and~\ref{tab:results-swissgov} at the 5\% significance level.

\paragraph{Cross-domain transfer is limited for encoders.}
Table~\ref{tab:results-cross-domain} analyzes how well an encoder model can be applied cross-domain without further fine-tuning.
We find that such a cross-domain transfer yields worse accuracy than using the model directly after the distillation step, without any fine-tuning.
This is an important limitation of fine-tuned encoder models, and future work could investigate how to improve their generalization.

\paragraph{Encoder models are orders of magnitude faster at inference.}
While the encoders do not reach the accuracy of LLMs, they are much faster~(Table~\ref{tab:inference-latency}), which makes them attractive for real-time applications.
Future work could explore speculative decoding or related techniques to speed up LLM-based predictions.

\begin{table}[t]
\centering
\input{include/results_inference_latency}
\caption{Mean inference latency for a bidirectional prediction on a SwissGov-RSD document pair. The SensiDiff models were run locally using a NVIDIA GeForce RTX 2080 Ti GPU; the cloud-based LLM measurements are based on API calls to Google Cloud, DeepSeek and Azure, respectively.}
\label{tab:inference-latency}
\end{table}

\section{Conclusion}
We demonstrated that LLMs are state of the art in structured cross-lingual text comparison, and presented a distillation approach that teaches encoder models to perform the same task, trading much higher efficiency with some loss in accuracy.
Experiments showed that distillation improves downstream accuracy and transfer between languages.
The resulting models, called \textbf{SensiDiff}, are shared with the community.

\section*{Limitations}
The experiments in this paper are mainly limited by the data that we used:
\begin{itemize}
    \item The training and evaluation are only performed on text pairs where one side is English;
    \item The DSD/X-DSD benchmark is limited to short individual sentences (while SwissGov-RSD covers multi-paragraph webpages but fewer languages);
    \item The X-DSD benchmark was adapted by us from DSD using machine translation.
\end{itemize}
\noindent{}These limitations could lead to an over-estimation of the capabilities of NLP systems in structured text comparison.
It is plausible that the systems we evaluated will perform worse in the comparison of text in two non-English languages, longer documents, and human-translation text pairs, or when directly labeling text in underrepresented languages.

\section*{Ethical Considerations}
No specific ethical risks have been identified for this work.
The artifacts used in this work, except for the proprietary LLMs, have open licenses (see Table~\ref{tab:artifacts}) and due to their origin, the datasets are unlikely to contain personally identifiable information or offensive content.

\section*{Acknowledgments}
Cursor, Codex and Claude were used for aiding with software implementation.
This work was funded by the Swiss National Science Foundation (project InvestigaDiff; no.~10000503).
We thank the anonymous reviewers for helpful feedback.


\bibliography{custom}

\appendix

\section{X-Span-Similarity Dataset (X-DSD)}
\label{app:x-ssd}

We extend the span similarity dataset by~\citet{lozano-etal-2026-explainable} to a cross-lingual setting covering 54 languages by translating each side of every English premise--hypothesis pair into a target language and pairing it with the untranslated English side. This yields 400 samples per test split and 1{,}600 per train split and language pair, a total of 108{,}000 cross-lingual samples.

The 54 languages are the union of those in WMT24++~\citep{deutsch-etal-2025-wmt24}, WMT25~\citep{lavie-etal-2025-findings}, and SwissGov-RSD~\citep{wastl-etal-2026-swissgov}, keeping only one variety per group of mutually intelligible varieties that share the same script (e.g., Portuguese (Brazil) vs. \underline{Portuguese (Portugal)}). A full list of included languages, their language codes, scripts, and resourcedness is presented in Table~\ref{tab:lang-list}.

\begin{figure}
  \centering
  \includegraphics[width=\linewidth]{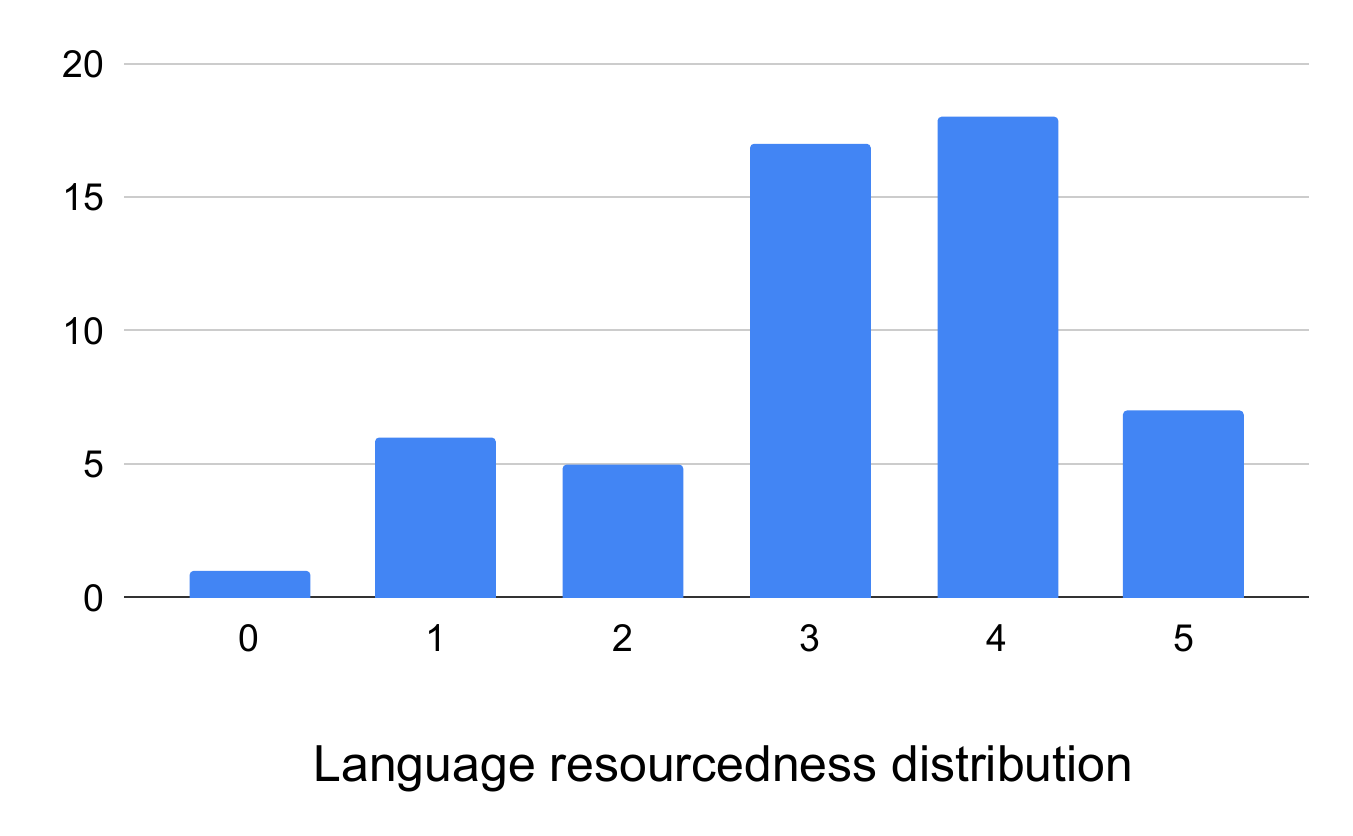}
  \caption{Distribution of the level of resourcedness of the languages covered in X-DSD according to the \citet{Joshi2020-mi} taxonomy. 0=lowest and 5=highest resourcedness.}
  \label{fig:resource-distribution}
\end{figure}

We adopt the language resourcedness taxonomy by~\citet{Joshi2020-mi}, which they define as follows: class~0 (``The Left-Behinds'', almost no data of either kind), class~1 (``The Scraping-Bys'', some unlabeled but essentially no labeled data), class~2 (``The Hopefuls'', a small labeled footprint sustained by dedicated communities), class~3 (``The Rising Stars'', ample unlabeled data and a strong web presence, but limited labeled data), class~4 (``The Underdogs'', unlabeled data comparable to the top tier and active research communities, lagging only in labeled data), and class~5 (``The Winners'', extensive resources and sustained industrial investment). Distribution per resource level is shown in Figure~\ref{fig:resource-distribution}.

We translate with Gemini 3 Flash (\texttt{gemini-3-flash-preview}) using minimal reasoning, all other settings left at default, and the following prompt:

\begin{quote}\ttfamily
Translate the following English text into \{language\} without any additional text or comments:
\{text\}
\end{quote}

We remove annotations from the English text before translating,
and only retain the annotations on the English side of the cross-lingual sample. Each instance is therefore annotated on one side only.

We release the resulting \textit{x-span-similarity} dataset (X-DSD) under a CC-BY-SA-4.0 license compatible with the license of the source dataset.\footnote{\url{https://huggingface.co/datasets/ZurichNLP/x-span-similarity}}

\section{SwissGov-RSD Dataset Statistics}
\label{app:swissgov}

\begin{table}[!ht]
\centering
\input{include/swissgov_stats}
\caption{Statistics of the SwissGov-RSD splits. We report the average number of mmBERT subword tokens per non-English document. The text sequences in SwissGov-RSD are considerably longer than those in X-DSD, and there are fewer tokens with positive labels than in the distillation data.}
\label{tab:swissgov-stats}
\end{table}

\begin{table*}[]
\centering
\input{include/lang_list}
\caption{Languages included in the X-DSD dataset together with language codes, scripts, the language resourcedness value from~\citet{Joshi2020-mi}, and the evaluation group used in Table~\ref{tab:results-dsd} (HR, LR, or zero-shot). Zero-shot languages were not included in the distillation step.}
\label{tab:lang-list}
\end{table*}

\section{Distillation Training Data Preprocessing}
\label{app:wikimatrix-preprocessing}

We filter WikiMatrix \textsc{en}--\textsc{xx} sentence pairs before LLM annotation, by discarding short samples or samples that fail language identification with GlotLID v3~\cite{kargaran-etal-2023-glotlid}.
For each language pair, we order the remaining pairs by descending WikiMatrix margin score and select up to 500 pairs from the top and up to 500 from the middle.
This allows us to cover sentence pairs with various degrees of semantic divergence.

Of the 41{,}500 annotated pairs in Table~\ref{tab:wikimatrix-stats}, we use 40{,}500 for training and 1{,}000 for validation.

\begin{table*}[!ht]
\centering
\input{include/wikimatrix_stats}
\caption{Statistics of the WikiMatrix distillation data. We report the total number of mmBERT subword tokens on the non-English side, as well as the ratio of tokens with a positive label. The statistics cover the complete sentence pairs; during distillation, pairs longer than 512 subword tokens are truncated.}
\label{tab:wikimatrix-stats}
\end{table*}

\section{Examples of Distillation Data}
\label{app:wikimatrix-examples}

Table~\ref{tab:wikimatrix-examples} shows examples of LLM-annotated sentence pairs from the distillation data.

\begin{table*}[!ht]
\centering
\input{include/wikimatrix_examples}
\caption{Examples of LLM-annotated WikiMatrix sentence pairs used for distillation. The \texttt{\{\{~\}\}} markers are the spans that GPT 5.6 Terra marked as dissimilar to the respective other side. Each pair is annotated in two independent LLM calls, one per direction. Example~1 is a close translation with no marked spans. Example~2 shows partial divergence: the Italian sentence adds the genre and the publication year, while marking \{\{novel\}\} on the English side is an annotation error, since the Italian sentence does contain the word \textit{romanzo}. In Example~3 the two sentences state different facts, but only the English side is marked, which can also be considered an inconsistency by the LLM-based annotation process.}
\label{tab:wikimatrix-examples}
\end{table*}

\section{LLM Prompts}
\label{app:prompts}

Our LLM experiments use a span marking prompt adapted from \citet{lozano-etal-2026-explainable} that instructs the model to repeat Input A verbatim, surrounding the spans that are dissimilar to Input B with the markers \texttt{\{\{~\}\}}.
Our prompt additionally allows the model to answer \texttt{pass} if the two texts are equivalent.
The placeholders \promptvar{text\_a} and \promptvar{text\_b} are filled with the pair of texts to be compared.
We use three variants of the prompt, which differ in their few-shot examples and in whether they mention that the two inputs may be in different languages.

\subsection{Monolingual Prompt}
\label{app:prompt-dsd}

The following prompt is used for the monolingual DSD benchmark.
Its few-shot examples are English sentence pairs.

\input{include/prompt_dsd}

\subsection{Cross-Lingual Prompt}
\label{app:prompt-xdsd}

The following prompt is used for the cross-lingual X-DSD benchmark.
It is a variant of the monolingual prompt in which Input B of each few-shot example has been translated into another language, and which explicitly asks the model not to translate Input A.

\input{include/prompt_xdsd}

\subsection{Prompt for SwissGov / Distillation}
\label{app:prompt-wikimatrix}

The following prompt is used to annotate the Wikimatrix sentence pairs that serve as distillation data.
Since these pairs are parallel sentences from Wikipedia, the few-shot examples are drawn from the same domain, and one of them illustrates the \texttt{pass} response.

\input{include/prompt_wikimatrix}

\section{Distillation Training Details}
\label{app:distillation-hyperparams}

We used 4 NVIDIA Grace Hopper nodes for running the experiments.
The compute budget for all experiments was 100 node hours.

We train with AdamW, weight decay $0.01$, bf16 precision, batch size 32, and a linear learning-rate schedule with warmup ratio $0.06$, following \citet{pmlr-v306-marone26a}.
To select the best checkpoint, we perform a hyperparameter search over learning rates $\{2,3,4,5\}\!\times\!10^{-5}$, independently for each downstream task, based on validation performance on the corresponding task data.
We distill for one epoch; a two-epoch variant is ablated in Appendix~\ref{app:ablations}.
The selected learning rates for DSD/X-DSD are $2\!\times\!10^{-5}$ (XLM-R-base), $3\!\times\!10^{-5}$ (mmBERT-small), and $4\!\times\!10^{-5}$ (mmBERT-base); for SwissGov-RSD they are $4\!\times\!10^{-5}$ (mmBERT-small) and $3\!\times\!10^{-5}$ (mmBERT-base).

\section{Fine-tuning Details and Validation Results}
\label{app:finetuning-hyperparams}

We use the same fixed training recipe as for distillation (AdamW, weight decay $0.01$, warmup ratio $0.06$, bf16, batch size 32), following \citet{pmlr-v306-marone26a}.
We select learning rate $\in\{2,3,4,5\}\!\times\!10^{-5}$ and epochs $\in\{1,2,3,5,10,15,20\}$ on a held-out validation set (F1 for DSD/X-DSD, Spearman $\rho$ for SwissGov-RSD).
Table~\ref{tab:finetuning-hyperparams-selected} reports the selected values and validation scores.

\begin{table*}[!ht]
\centering
\input{include/finetuning_hyperparams_selected}
\caption{Best-performing fine-tuning hyperparameters and corresponding validation scores.}
\label{tab:finetuning-hyperparams-selected}
\end{table*}

\section{Ablations of Distillation and Fine-tuning Data}
\label{app:ablations}

Table~\ref{tab:results-ablations} shows that extending distillation from one to two epochs has a mostly negative effect, and that fine-tuning on all 44 languages hurts X-DSD performance, while still demonstrating a relative advantage of distillation over the baseline.

\begin{table*}[!ht]
\centering
\input{include/results_ablations}
\caption{Ablations of training settings (distillation epochs and fine-tuning languages) for mmBERT.}
\label{tab:results-ablations}
\end{table*}

\section{One-sided vs.\ Two-sided Predictions}
\label{app:one-vs-two-sided}

Table~\ref{tab:results-one-vs-two-sided} shows that one-sided predictions outperform two-sided predictions across all settings on SwissGov-RSD and in two of the four settings on both DSD and X-DSD.

\begin{table*}[!ht]
\centering
\input{include/results_one_vs_two_sided}
\caption{Comparison of one-sided and two-sided predictions for fine-tuned mmBERT models. The two variants differ in training as well as in inference: with two-sided prediction, the model is trained to predict labels for the tokens of both texts at once, and one forward pass labels the whole pair; with one-sided prediction, it is trained to predict labels for one of the two texts only, and the pair is encoded twice, in both orders, to label both sides.}
\label{tab:results-one-vs-two-sided}
\end{table*}

\begin{table*}[!t]
\centering
\small
\begin{tabular*}{\textwidth}{@{\extracolsep{\fill}}@{}llcl@{}}
\toprule
\textbf{Artifact} & \textbf{Citation} & \textbf{URL} & \textbf{License} \\
\midrule
mmBERT & \citet{pmlr-v306-marone26a} & \href{https://huggingface.co/jhu-clsp/mmBERT-base}{\ExternalLink} & MIT \\
Qwen3-Embedding & \citet{zhang2025qwen3embeddingadvancingtext} & \href{https://huggingface.co/Qwen/Qwen3-Embedding-4B}{\ExternalLink} & Apache-2.0 \\
XLM-R & \citet{conneau-etal-2020-unsupervised} & \href{https://huggingface.co/FacebookAI/xlm-roberta-base}{\ExternalLink} & MIT \\
SensiDiff models & This paper & \href{https://hf.co/ZurichNLP/sensidiff-base}{\ExternalLink} & MIT \\
\midrule
Wikimatrix & \citet{schwenk-etal-2021-wikimatrix} & \href{https://github.com/facebookresearch/LASER/tree/main/tasks/WikiMatrix}{\ExternalLink} & CC-BY-SA \\
SwissGov-RSD & \citet{wastl-etal-2026-swissgov} & \href{https://huggingface.co/datasets/ZurichNLP/SwissGov-RSD}{\ExternalLink} & CC-BY \\
DSD (SSD) & \citet{lozano-etal-2026-explainable} & \href{https://huggingface.co/datasets/tum-nlp/span-similarity-dataset}{\ExternalLink} & CC-BY-SA \\
X-DSD & This paper & \href{https://huggingface.co/datasets/ZurichNLP/x-span-similarity}{\ExternalLink} & CC-BY-SA \\
\bottomrule
\end{tabular*}
\caption{Open artifacts used in this work.}
\label{tab:artifacts}
\end{table*}

\section{DiffAlign\textsubscript{CTF} Details}
\label{app:diffalign}

\begin{figure}
  \centering

  \includegraphics[width=\linewidth]{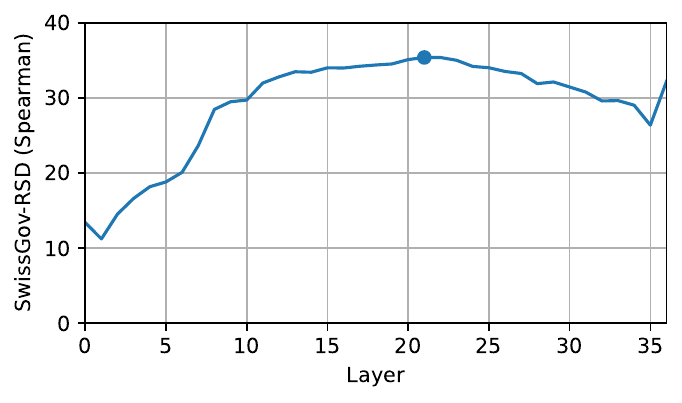}

  \vspace{0.5em}

  \includegraphics[width=\linewidth]{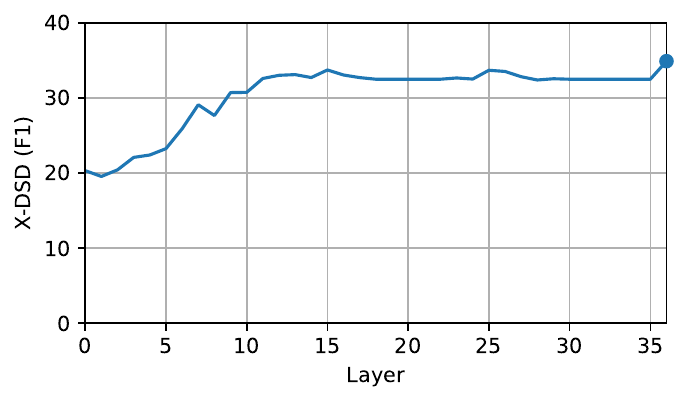}

  \caption{Performance across encoder layers on the EN--DE development splits. The top plot shows Spearman correlation on SwissGov-RSD, and the bottom plot shows F1 on X-Span-Similarity.}
  \label{fig:layer-search}
\end{figure}

For DiffAlign\textsubscript{CTF}, we use Qwen3-Embedding-4B~\cite{zhang2025qwen3embeddingadvancingtext}, the best-performing long-context encoder in the word alignment experiments of~\citet{wastl-etal-2026-scaling}.
We sweep over all $L{=}37$ hidden-state layers (the embedding layer plus each of the  transformer layers) on the EN--DE development split, evaluating with Spearman correlation for the SwissGov task and F1 for the cross-lingual DSD (x-span-similarity) task. Figure~\ref{fig:layer-search} shows that the two tasks favor different layers: SwissGov peaks at layer 21 (Spearman $\rho = 35.4$), while x-span-similarity peaks at layer 36 (F1 $= 34.9$). Optimizing the layer leads to a gain of 3.2 Spearman over the last layer\footnote{Note that this value differs slightly from the EN--DE results in~\citet{wastl-etal-2026-swissgov}, since they report results on the full SwissGov dataset without development/test splits.}. For X-DSD, the last layer is the best-performing layer. We use these per-task best layers for all subsequent test-set evaluations.

\section{Artifacts}
\label{app:artifacts}

Table~\ref{tab:artifacts} lists the open models and datasets with their citations, URLs, and licenses.

\section{Qualitative Analysis of Predictions on X-DSD}
\label{app:quali}
To complement the quantitative results, we manually inspect English--German and English--Croatian X-DSD predictions (Table~\ref{tab:qualitative-examples}). 

In line with Table~\ref{tab:results-dsd}, distillation has a positive but encoder-dependent effect: it is most prominent for the weaker base encoders, mmBERT-small and XLM-R base, which go from missing differences entirely to matching the gold annotation conventions closely (Example~1: both encoders recover \difftok{HP}/\difftok{dive}/\difftok{computers} from near-zero scores, while all seven LLMs catch only ``HP''; Example~2: mmBERT-small base recovers all six gold tokens from a blank prediction, outperforming every LLM, all of them mark only ``agreement'').
For mmBERT-base, the strongest base encoder, the effect is smaller and can go in either direction: in Example~1 it loses two of three tokens that agree with gold annotations after distillation.

We further compare low/no-reasoning and high-reasoning variants of Gemini~3.6~Flash and GPT~5.6~Terra, since we observe that reasoning may lead to performance degradation for difference detection. We find that high reasoning can lead to labeling of differences in samples that do not contain any differences according to gold labels (Examples~3--4). This effect is consistent across EN--DE/HR. These cases are better described as disagreements about edge cases than as outright errors. Neither the German ``einzigartiger'' (``unique'')  nor the Croatian ``ukazao'' (``suggested'' or ``pointed out'') corresponds fully to ``special'' and ``proposed'', respectively. Therefore, under a strict reading, the high-reasoning marks are defensible but do not agree with the X-DSD gold data.

\begin{table*}[t]
\centering
\footnotesize
\setlength{\tabcolsep}{3pt}
\newcolumntype{L}[1]{>{\raggedright\arraybackslash}p{#1}}
\begin{tabular}{@{}L{4.0cm}L{3.6cm}p{\dimexpr\textwidth-7.6cm-4\tabcolsep\relax}@{}}
\toprule
 & \textbf{Side / System} & \textbf{Prediction} \\
\midrule
\multirow{15}{=}{1: Distillation moves predictions closer to X-DSD span conventions \newline \textit{(X-DSD \textsc{en}--\textsc{de}, test-15)}}
 & A: \textsc{de} & Das Modell wurde in einigen Suunto - Tauchcomputern verwendet . \\
  & A: \textsc{en} & The model has been used in some Suunto dive computers . \\
 & B: \textsc{en} Gold & The model has been used in some \difftok{HP} \difftok{dive} \difftok{computers} . \\
\addlinespace[2pt]
 & Gemma 4 31B IT & The model has been used in some \difftok{HP} dive computers . \\
 & DeepSeek V4 Flash & The model has been used in some \difftok{HP} dive computers . \\
 & Gemini 3.6 Flash & The model has been used in some \difftok{HP} dive computers . \\
 & Gemini 3.6 Flash \newline \hspace*{1em}(high reasoning) & The model has been used in some \difftok{HP} dive computers . \\
 & GPT 5.1 & The model has been used in some \difftok{HP} dive computers . \\
 & GPT 5.6 Terra & The model has been used in some \difftok{HP} dive computers . \\
 & GPT 5.6 Terra \newline \hspace*{1em}(high reasoning) & The model has been used in some \difftok{HP} dive computers . \\
\addlinespace[2pt]
 & mmBERT-small & The model has been used in some HP dive computers . \\
 & \hspace*{1em}+ distillation & The model has been used in some \difftokg{100}{HP} \difftokg{89}{dive} \difftokg{92}{computers} . \\
 & mmBERT-base & The model has been used in some \difftokg{100}{HP} \difftokg{100}{dive} \difftokg{100}{computers} . \\
 & \hspace*{1em}+ distillation & The model has been used in some \difftokg{62}{HP} dive computers . \\
 & XLM-R base & The model has been used in some HP dive computers . \\
 & \hspace*{1em}+ distillation & The model has been used in some \difftokg{86}{HP} \difftokg{79}{dive} \difftokg{63}{computers} . \\
\addlinespace[2pt]
\midrule
\multirow{15}{=}{2: Distillation moves predictions closer to X-DSD span conventions \newline \textit{(X-DSD \textsc{en}--\textsc{hr}, test-371)}}
 & A: \textsc{hr} & Postoji kontroverza oko zahtjeva za dodjelu zemljišta zajednicama u Novom Meksiku . \\
  & A: \textsc{en} & There is controversy over community land grant claims in New Mexico . \\
 & B: \textsc{en} Gold & There is \difftok{agreement} \difftok{on} \difftok{community} \difftok{land} \difftok{grant} \difftok{claims} in New Mexico . \\
\addlinespace[2pt]
 & Gemma 4 31B IT & There is \difftok{agreement} on community land grant claims in New Mexico . \\
 & DeepSeek V4 Flash & There is \difftok{agreement} on community land grant claims in New Mexico . \\
 & Gemini 3.6 Flash & There is \difftok{agreement} on community land grant claims in New Mexico . \\
 & Gemini 3.6 Flash \newline \hspace*{1em}(high reasoning) & There is \difftok{agreement} on community land grant claims in New Mexico . \\
 & GPT 5.1 & There is \difftok{agreement} on community land grant claims in New Mexico . \\
 & GPT 5.6 Terra & There is \difftok{agreement} on community land grant claims in New Mexico . \\
 & GPT 5.6 Terra \newline \hspace*{1em}(high reasoning) & There is \difftok{agreement} on community land grant claims in New Mexico . \\
\addlinespace[2pt]
 & mmBERT-small & There is \difftokg{100}{agreement} on community land grant claims in New Mexico . \\
 & \hspace*{1em}+ distillation & There is \difftokg{100}{agreement} \difftokg{100}{on} \difftokg{100}{community} \difftokg{100}{land} \difftokg{100}{grant} \difftokg{100}{claims} in New Mexico . \\
 & mmBERT-base & There \difftokg{65}{is} \difftokg{100}{agreement} \difftokg{95}{on} community land grant claims in New Mexico . \\
 & \hspace*{1em}+ distillation & There is \difftokg{97}{agreement} \difftokg{97}{on} \difftokg{20}{community} land grant \difftokg{20}{claims} in New Mexico . \\
 & XLM-R base & There is agreement on community land grant claims in New Mexico . \\
 & \hspace*{1em}+ distillation & There is \difftokg{65}{agreement} n community land grant claims in New Mexico . \\
\addlinespace[2pt]
\bottomrule
\end{tabular}
\caption{Representative examples from the qualitative analysis. Highlighting indicates tokens marked as dissimilar; shading intensity corresponds to the predicted score. X-DSD gold labels are defined on the English side only.}
\label{tab:qualitative-examples}
\end{table*}

\begin{table*}[t]\ContinuedFloat
\centering
\footnotesize
\setlength{\tabcolsep}{3pt}
\begin{tabular}{@{}L{4.0cm}L{3.6cm}p{\dimexpr\textwidth-7.6cm-4\tabcolsep\relax}@{}}
\toprule
 & \textbf{Side / System} & \textbf{Prediction} \\
\midrule

\multirow{15}{=}{3: Reasoning can lead to more strict difference labeling when confronted with edge cases\newline \textit{(X-DSD \textsc{en}--\textsc{de}, test-76)}}
 & B: \textsc{de} & Dies ist ein einzigartiger Fall der vollständigen Grothendieck - Periodenvermutung . \\
  & B: \textsc{en} & This is a unique instance of the complete Grothendieck period conjecture . \\
 & A: \textsc{en} Gold & This is a special case of the full Grothendieck period conjecture . \\
\addlinespace[2pt]
 & Gemini 3.6 Flash & This is a special case of the full Grothendieck period conjecture . \\
 & Gemini 3.6 Flash \newline \hspace*{1em}(high reasoning) & This is a \difftok{special} case of the full Grothendieck period conjecture . \\
 & GPT 5.6 Terra & This is a special case of the full Grothendieck period conjecture . \\
 & GPT 5.6 Terra \newline \hspace*{1em}(high reasoning) & This is a \difftok{special} case of the full Grothendieck period conjecture . \\

\midrule
\multirow{6}{=}{4: Reasoning can lead to more strict difference labeling when confronted with edge cases\newline \textit{(X-DSD \textsc{en}--\textsc{hr}, test-97)}}
 & A: \textsc{hr} & Ilija Časule je posebno ukazao na upadljive razlike između buruškog i izumrlih frigijskih jezika . \\
  & A: \textsc{en} & In particular, Ilija Casule has suggested striking differences between Burushaski and the extinct Phrygian languages . \\
 & B: \textsc{en} Gold & In particular , Ilija Casule has proposed significant differences between Burushaski and the extinct Phrygian languages . \\
\addlinespace[2pt]
 & Gemini 3.6 Flash & In particular , Ilija Casule has proposed significant differences between Burushaski and the extinct Phrygian languages . \\
 & Gemini 3.6 Flash \newline \hspace*{1em}(high reasoning) & In particular , Ilija Casule \difftok{has} \difftok{proposed} significant differences between Burushaski and the extinct Phrygian languages . \\
 & GPT 5.6 Terra & In particular , Ilija Casule has proposed significant differences between Burushaski and the extinct Phrygian languages . \\
 & GPT 5.6 Terra \newline \hspace*{1em}(high reasoning) & In particular , Ilija Casule has \difftok{proposed} significant differences between Burushaski and the extinct Phrygian languages . \\
\bottomrule
\end{tabular}
\caption{(continued) Representative examples from the qualitative analysis.}
\end{table*}

\end{document}

%% file: include/results_dsd.tex
\footnotesize
\begin{tabularx}{\textwidth}{lYYYYY}
\toprule
 & \multicolumn{1}{>{\centering\arraybackslash}Y}{\textbf{Monolingual}} & \multicolumn{3}{c}{\textbf{Cross-lingual (\textsc{en}--\textsc{xx})}} & \\
\cmidrule(lr){2-2} \cmidrule(lr){3-5}
\textbf{System} & \textbf{\textsc{en}--\textsc{en}} & \textbf{HR Lang.} & \textbf{LR Lang.} & \textbf{Zero-shot} & \textbf{Mean} \\
\midrule
\textit{Unsupervised approaches} & & & & & \\[0.2em]
DiffAlign\textsubscript{CTF} (Qwen3-Embedding-4B) & 51.9 $\pm$ 6.6 & 49.7 $\pm$ 4.2 & 44.5 $\pm$ 3.8 & 46.1 $\pm$ 3.7 & 48.5 $\pm$ 4.0 \\[0.2em]
LLM (Gemma 4 31B IT; \textit{minimal} reasoning) & \underline{78.0 $\pm$ 4.4} & 76.4 $\pm$ 2.8 & 77.4 $\pm$ 2.8 & 73.5 $\pm$ 2.6 & 76.0 $\pm$ 2.7 \\
LLM (DeepSeek V4 Flash; \textit{high} reasoning) & 72.5 $\pm$ 4.7 & 69.7 $\pm$ 2.9 & 70.2 $\pm$ 2.8 & 67.8 $\pm$ 2.7 & 69.5 $\pm$ 2.8 \\
LLM (Gemini 3.6 Flash; \textit{minimal} reasoning) & 73.5 $\pm$ 4.8 & 72.2 $\pm$ 2.9 & 72.8 $\pm$ 3.0 & 69.7 $\pm$ 2.8 & 71.8 $\pm$ 2.8 \\
LLM (Gemini 3.6 Flash; \textit{high} reasoning) & 71.6 $\pm$ 4.7 & 70.8 $\pm$ 3.2 & 71.6 $\pm$ 3.0 & 70.9 $\pm$ 3.0 & 70.9 $\pm$ 3.1 \\
\rowcolor{whitesmoke}
LLM (GPT 5.6 Terra; \textit{no} reasoning)\textsuperscript{\textdagger} & 75.0 $\pm$ 4.2 & \underline{77.7 $\pm$ 2.7} & \underline{78.4 $\pm$ 2.8} & \underline{74.7 $\pm$ 2.7} & \underline{77.2 $\pm$ 2.7} \\
LLM (GPT 5.6 Terra; \textit{high} reasoning) & 75.6 $\pm$ 4.4 & 74.5 $\pm$ 2.8 & 74.7 $\pm$ 2.7 & 71.8 $\pm$ 2.7 & 74.0 $\pm$ 2.6 \\
\midrule
\textit{Fine-tuned on \textsc{en}--\{\textsc{en},\textsc{de},\textsc{fr},\textsc{it}\}} & & & & & \\[0.2em]
XLM-R-base & 55.1 $\pm$ 6.2 & 47.0 $\pm$ 3.9 & 44.8 $\pm$ 4.0 & 42.8 $\pm$ 3.7 & 46.2 $\pm$ 3.7 \\
\rowcolor{lightblue}
– with prior distillation & 65.0 $\pm$ 5.8 & 57.4 $\pm$ 3.5 & 54.1 $\pm$ 3.6 & 51.2 $\pm$ 3.2 & 56.1 $\pm$ 3.5 \\
mmBERT-small & 64.3 $\pm$ 5.7 & 51.2 $\pm$ 3.4 & 40.3 $\pm$ 3.0 & 41.2 $\pm$ 3.0 & 48.4 $\pm$ 3.2 \\
\rowcolor{lightblue}
– with prior distillation & 69.8 $\pm$ 5.2 & 60.3 $\pm$ 3.0 & 51.1 $\pm$ 3.1 & 49.6 $\pm$ 2.6 & 57.5 $\pm$ 2.7 \\
[0.2em]
mmBERT-base & 68.4 $\pm$ 5.2 & 58.8 $\pm$ 3.3 & 51.4 $\pm$ 3.3 & 47.4 $\pm$ 2.7 & 56.1 $\pm$ 3.0 \\
\rowcolor{lightblue}
– with prior distillation & \underline{77.8 $\pm$ 5.0} & \underline{68.8 $\pm$ 3.4} & \underline{63.0 $\pm$ 3.3} & \underline{59.8 $\pm$ 2.7} & \underline{66.7 $\pm$ 3.2} \\
\bottomrule
\end{tabularx}

%% file: include/results_swissgov.tex
\footnotesize
\begin{tabularx}{\textwidth}{lYYYY}
\toprule
\textbf{System} & \textbf{\textsc{en}--\textsc{de}} & \textbf{\textsc{en}--\textsc{fr}} & \textbf{\textsc{en}--\textsc{it}} & \textbf{Mean} \\
\midrule
\textit{Unsupervised approaches} & & & & \\[0.2em]
DiffAlign\textsubscript{CTF} (Qwen3-Embedding-4B) & 34.2 $\pm$ 0.9 & 19.2 $\pm$ 0.8 & 36.5 $\pm$ 0.8 & 30.0 $\pm$ 0.5 \\[0.2em]
LLM (Gemma 4 31B IT; \textit{minimal} reasoning) & 56.5 $\pm$ 1.4 & 16.8 $\pm$ 1.3 & 36.7 $\pm$ 1.3 & 36.6 $\pm$ 0.8 \\
LLM (DeepSeek V4 Flash; \textit{high} reasoning) & \underline{63.6 $\pm$ 1.2} & 21.9 $\pm$ 1.4 & 49.2 $\pm$ 1.2 & 44.9 $\pm$ 0.8 \\
LLM (Gemini 3.6 Flash; \textit{minimal} reasoning) & 54.7 $\pm$ 1.4 & 18.9 $\pm$ 1.3 & 44.2 $\pm$ 1.3 & 39.3 $\pm$ 0.7 \\
LLM (Gemini 3.6 Flash; \textit{high} reasoning) & 60.8 $\pm$ 1.2 & \underline{24.3 $\pm$ 1.5} & \underline{55.2 $\pm$ 1.2} & \underline{46.8 $\pm$ 0.8} \\
\rowcolor{whitesmoke}
LLM (GPT 5.6 Terra; \textit{no} reasoning)\textsuperscript{\textdagger} & 52.3 $\pm$ 1.5 & 19.3 $\pm$ 1.4 & 47.1 $\pm$ 1.3 & 39.6 $\pm$ 0.8 \\
LLM (GPT 5.6 Terra; \textit{high} reasoning) & 60.1 $\pm$ 1.3 & 21.2 $\pm$ 1.4 & 53.4 $\pm$ 1.2 & 44.9 $\pm$ 0.8 \\
\midrule
\textit{Fine-tuned on SwissGov-RSD training data} & & & & \\[0.2em]
mmBERT-small & 40.0 $\pm$ 0.8 & 24.9 $\pm$ 0.8 & 41.3 $\pm$ 0.8 & 35.4 $\pm$ 0.5 \\
\rowcolor{lightblue}
– with prior distillation & 42.5 $\pm$ 0.8 & \underline{26.3 $\pm$ 0.8} & 43.1 $\pm$ 0.7 & 37.3 $\pm$ 0.5 \\[0.2em]
mmBERT-base & 41.8 $\pm$ 0.8 & 26.1 $\pm$ 0.8 & 43.9 $\pm$ 0.8 & 37.3 $\pm$ 0.4 \\
\rowcolor{lightblue}
– with prior distillation & \underline{42.9 $\pm$ 0.7} & 26.0 $\pm$ 0.8 & \underline{44.7 $\pm$ 0.7} & \underline{37.9 $\pm$ 0.5} \\
\bottomrule
\end{tabularx}

%% file: include/results_cross_domain.tex
\footnotesize
\begin{tabular*}{\textwidth}{@{\extracolsep{\fill}}lrrr@{}}
\toprule
 & \multicolumn{3}{c}{\textbf{Evaluation data}} \\
\cmidrule(l){2-4}
\textbf{Training setting} & \textbf{Wikimatrix validation set} & \textbf{DSD/X-DSD} & \textbf{SwissGov-RSD} \\
\midrule
Fine-tuning on DSD/X-DSD (no distillation) & 50.0 $\pm$ 2.2 & 56.1 $\pm$ 3.0 & 7.9 $\pm$ 0.5 \\
Fine-tuning on SwissGov-RSD (no distillation) & 55.9 $\pm$ 2.3 & 38.9 $\pm$ 2.5 & 37.3 $\pm$ 0.4 \\
Distillation on Wikimatrix (no fine-tuning) & \underline{81.3 $\pm$ 1.8} & 61.2 $\pm$ 3.7 & 30.1 $\pm$ 0.5 \\
Distillation on Wikimatrix + Fine-tuning on DSD/X-DSD & 78.2 $\pm$ 1.8 & \underline{66.7 $\pm$ 3.2} & 23.2 $\pm$ 0.5 \\
Distillation on Wikimatrix + Fine-tuning on SwissGov-RSD & 79.6 $\pm$ 1.8 & 58.4 $\pm$ 3.6 & \underline{37.9 $\pm$ 0.5} \\
\bottomrule
\end{tabular*}

%% file: include/results_inference_latency.tex
\small
\begin{tabular*}{\columnwidth}{@{\extracolsep{\fill}}@{}lr@{}}
\toprule
\textbf{System} & \textbf{Latency} \\
\midrule
\mbox{LLM (Gemma 4 31B IT; \textit{min.} reasoning; cloud)} & 25.34\,s \\
\mbox{LLM (Gemma 4 31B IT; \textit{min.} reasoning; local)} & 10.69\,s \\
\mbox{LLM (DeepSeek V4 Flash; \textit{high}; cloud)} & 93.02\,s \\
\mbox{LLM (Gemini 3.6 Flash; \textit{min.} reasoning; cloud)} & 4.92\,s \\
\mbox{LLM (Gemini 3.6 Flash; \textit{high} reasoning; cloud)} & 82.22\,s \\
\mbox{LLM (GPT 5.6 Terra; \textit{no} reasoning; cloud)} & 7.71\,s \\
\mbox{LLM (GPT 5.6 Terra; \textit{high} reasoning; cloud)} & 29.21\,s \\
\midrule
SensiDiff (mmBERT-small; local) & 0.11\,s \\
SensiDiff (mmBERT-base; local) & 0.14\,s \\
\bottomrule
\end{tabular*}

%% file: include/swissgov_stats.tex
\small
\begin{tabular*}{\columnwidth}{@{\extracolsep{\fill}}lrrr@{}}
\toprule
 & \textbf{Documents} & \textbf{Tokens} & \textbf{Positive labels (\%)} \\
\midrule
\textit{Validation} \\
\quad \textsc{en}--\textsc{de} & 168 & 552.3 & 12.7 \\
\quad \textsc{en}--\textsc{fr} & 168 & 605.6 & 10.2 \\
\quad \textsc{en}--\textsc{it} & 168 & 605.1 & 18.2 \\
\midrule
\textit{Test} \\
\quad \textsc{en}--\textsc{de} & 56 & 609.9 & 10.7 \\
\quad \textsc{en}--\textsc{fr} & 56 & 670.3 & 8.9 \\
\quad \textsc{en}--\textsc{it} & 56 & 674.5 & 16.4 \\
\bottomrule
\end{tabular*}

%% file: include/lang_list.tex
\small
\begin{tabular}{@{}lllrr@{}}
\toprule
\textbf{Language} & \textbf{Language Code} & \textbf{Script} & \textbf{Resourcedness} & \textbf{Group} \\
\midrule
Arabic (Egypt) & \textsc{ar\_EG} & Arabic & 5 & HR \\
Arabic (Saudi Arabia) & \textsc{ar\_SA} & Arabic & 5 & HR \\
Bengali & \textsc{bn\_IN} & Bengali & 3 & HR \\
Bhojpuri & \textsc{bho\_IN} & Devanagari & 1 & Zero-shot \\
Bulgarian & \textsc{bg\_BG} & Cyrillic & 3 & HR \\
Catalan & \textsc{ca\_ES} & Latin & 4 & HR \\
Chinese (Mandarin, China) & \textsc{zh\_CN} & Han (Simplified) & 5 & HR \\
Croatian & \textsc{hr\_HR} & Latin & 4 & HR \\
Czech & \textsc{cs\_CZ} & Latin & 4 & HR \\
Danish & \textsc{da\_DK} & Latin & 3 & HR \\
Dutch & \textsc{nl\_NL} & Latin & 4 & HR \\
Estonian & \textsc{et\_EE} & Latin & 3 & Zero-shot \\
Farsi & \textsc{fa\_IR} & Arabic & 4 & HR \\
Filipino & \textsc{fil\_PH} & Latin & 3 & Zero-shot \\
Finnish & \textsc{fi\_FI} & Latin & 4 & HR \\
French (France) & \textsc{fr\_FR} & Latin & 5 & HR \\
German & \textsc{de\_DE} & Latin & 5 & HR \\
Greek & \textsc{el\_GR} & Greek & 3 & HR \\
Gujarati & \textsc{gu\_IN} & Gujarati & 1 & Zero-shot \\
Hebrew & \textsc{he\_IL} & Hebrew & 3 & HR \\
Hindi & \textsc{hi\_IN} & Devanagari & 4 & HR \\
Hungarian & \textsc{hu\_HU} & Latin & 4 & HR \\
Icelandic & \textsc{is\_IS} & Latin & 2 & Zero-shot \\
Indonesian & \textsc{id\_ID} & Latin & 3 & HR \\
Italian & \textsc{it\_IT} & Latin & 4 & HR \\
Japanese & \textsc{ja\_JP} & Japanese & 5 & HR \\
Kannada & \textsc{kn\_IN} & Kannada & 1 & Zero-shot \\
Korean & \textsc{ko\_KR} & Hangul & 4 & HR \\
Latvian & \textsc{lv\_LV} & Latin & 3 & Zero-shot \\
Lithuanian & \textsc{lt\_LT} & Latin & 3 & HR \\
Malayalam & \textsc{ml\_IN} & Malayalam & 1 & LR \\
Marathi & \textsc{mr\_IN} & Devanagari & 2 & LR \\
Masai & \textsc{mas\_KE} & Latin & 0 & Zero-shot \\
Norwegian & \textsc{nb\_NO} & Latin & 1 & LR \\
Polish & \textsc{pl\_PL} & Latin & 4 & HR \\
Portuguese (Portugal) & \textsc{pt\_PT} & Latin & 4 & HR \\
Punjabi & \textsc{pa\_IN} & Gurmukhi & 2 & LR \\
Romanian & \textsc{ro\_RO} & Latin & 3 & HR \\
Russian & \textsc{ru\_RU} & Cyrillic & 4 & HR \\
Serbian (Latin) & \textsc{sr\_Latn\_RS} & Latin & 4 & HR \\
Serbian (Cyrillic) & \textsc{sr\_Cyrl\_RS} & Cyrillic & 4 & HR \\
Slovak & \textsc{sk\_SK} & Latin & 3 & HR \\
Slovenian & \textsc{sl\_SI} & Latin & 3 & HR \\
Spanish (Mexico) & \textsc{es\_MX} & Latin & 5 & HR \\
Swahili (Kenya) & \textsc{sw\_KE} & Latin & 2 & LR \\
Swedish & \textsc{sv\_SE} & Latin & 4 & HR \\
Tamil & \textsc{ta\_IN} & Tamil & 3 & HR \\
Telugu & \textsc{te\_IN} & Telugu & 1 & LR \\
Thai & \textsc{th\_TH} & Thai & 3 & Zero-shot \\
Turkish & \textsc{tr\_TR} & Latin & 4 & HR \\
Ukrainian & \textsc{uk\_UA} & Cyrillic & 3 & HR \\
Urdu & \textsc{ur\_PK} & Arabic & 3 & HR \\
Vietnamese & \textsc{vi\_VN} & Latin & 4 & HR \\
Zulu & \textsc{zu\_ZA} & Latin & 2 & Zero-shot \\
\bottomrule
\end{tabular}

%% file: include/wikimatrix_stats.tex
\small
\begin{tabular}{@{}lllrrrr@{}}
\toprule
\textbf{Language} & \textbf{Code} & \textbf{Family} & \textbf{Pairs} & \textbf{Avg.\ Wikimatrix score} & \textbf{Tokens} & \textbf{Positive labels (\%)} \\
\midrule
Arabic & \textsc{ar} & Arabic & 1{,}000 & 1.09 & 34{,}116 & 8.5 \\
Bulgarian & \textsc{bg} & Slavic & 1{,}000 & 1.08 & 31{,}340 & 25.8 \\
Bengali & \textsc{bn} & Indo-Aryan & 1{,}000 & 1.07 & 49{,}097 & 26.3 \\
Catalan & \textsc{ca} & Romance & 1{,}000 & 1.09 & 34{,}283 & 21.4 \\
Czech & \textsc{cs} & Slavic & 1{,}000 & 1.07 & 29{,}803 & 28.9 \\
Danish & \textsc{da} & Germanic & 1{,}000 & 1.08 & 27{,}446 & 26.7 \\
German & \textsc{de} & Germanic & 1{,}000 & 1.08 & 24{,}055 & 25.3 \\
Greek & \textsc{el} & Hellenic & 1{,}000 & 1.08 & 42{,}603 & 16.6 \\
Spanish & \textsc{es} & Romance & 1{,}000 & 1.10 & 31{,}808 & 15.4 \\
Farsi & \textsc{fa} & Iranian & 1{,}000 & 1.07 & 28{,}100 & 33.8 \\
Finnish & \textsc{fi} & Uralic & 1{,}000 & 1.07 & 31{,}660 & 30.7 \\
French & \textsc{fr} & Romance & 1{,}000 & 1.09 & 25{,}990 & 15.1 \\
Hebrew & \textsc{he} & Semitic & 1{,}000 & 1.07 & 31{,}560 & 27.2 \\
Hindi & \textsc{hi} & Indo-Aryan & 1{,}000 & 1.07 & 36{,}958 & 35.4 \\
Croatian & \textsc{hr} & Slavic & 1{,}000 & 1.07 & 34{,}850 & 26.4 \\
Hungarian & \textsc{hu} & Uralic & 1{,}000 & 1.07 & 32{,}463 & 28.2 \\
Indonesian & \textsc{id} & Malayo-Polynesian & 1{,}000 & 1.09 & 28{,}814 & 9.0 \\
Italian & \textsc{it} & Romance & 1{,}000 & 1.09 & 28{,}023 & 13.3 \\
Japanese & \textsc{ja} & Japonic & 1{,}000 & 1.07 & 30{,}692 & 31.1 \\
Korean & \textsc{ko} & Koreanic & 1{,}000 & 1.06 & 42{,}249 & 40.4 \\
Lithuanian & \textsc{lt} & Baltic & 1{,}000 & 1.06 & 34{,}936 & 29.5 \\
Malayalam & \textsc{ml} & Dravidian & 1{,}000 & 1.07 & 48{,}764 & 57.8 \\
Marathi & \textsc{mr} & Indo-Aryan & 1{,}000 & 1.06 & 35{,}237 & 73.5 \\
Dutch & \textsc{nl} & Germanic & 1{,}000 & 1.08 & 25{,}333 & 27.9 \\
Norwegian & \textsc{no} & Germanic & 1{,}000 & 1.08 & 26{,}422 & 23.6 \\
Punjabi & \textsc{pa} & Indo-Aryan & 500 & 1.07 & 239{,}771 & 83.8 \\
Polish & \textsc{pl} & Slavic & 1{,}000 & 1.07 & 30{,}225 & 28.8 \\
Portuguese & \textsc{pt} & Romance & 1{,}000 & 1.10 & 29{,}319 & 9.7 \\
Romanian & \textsc{ro} & Romance & 1{,}000 & 1.09 & 31{,}107 & 15.4 \\
Russian & \textsc{ru} & Slavic & 1{,}000 & 1.08 & 24{,}425 & 21.9 \\
Slovak & \textsc{sk} & Slavic & 1{,}000 & 1.07 & 33{,}362 & 30.0 \\
Slovenian & \textsc{sl} & Slavic & 1{,}000 & 1.08 & 33{,}299 & 23.6 \\
Serbian & \textsc{sr} & Slavic & 1{,}000 & 1.07 & 32{,}496 & 27.4 \\
Swedish & \textsc{sv} & Germanic & 1{,}000 & 1.08 & 26{,}352 & 25.4 \\
Swahili & \textsc{sw} & Niger-Congo & 1{,}000 & 1.06 & 38{,}506 & 32.1 \\
Tamil & \textsc{ta} & Dravidian & 1{,}000 & 1.06 & 37{,}816 & 71.3 \\
Telugu & \textsc{te} & Dravidian & 1{,}000 & 1.05 & 41{,}604 & 52.0 \\
Turkish & \textsc{tr} & Turkic & 1{,}000 & 1.07 & 27{,}847 & 25.3 \\
Ukrainian & \textsc{uk} & Slavic & 1{,}000 & 1.07 & 30{,}249 & 29.6 \\
Urdu & \textsc{ur} & Indo-Aryan & 1{,}000 & 1.06 & 135{,}771 & 84.2 \\
Vietnamese & \textsc{vi} & Vietic & 1{,}000 & 1.08 & 33{,}372 & 9.1 \\
Chinese & \textsc{zh} & Chinese & 1{,}000 & 1.07 & 34{,}812 & 25.2 \\
\bottomrule
\end{tabular}

%% file: include/wikimatrix_examples.tex
\footnotesize
\setlength{\tabcolsep}{3pt}
\begin{tabular}{@{}p{4.0cm}p{1.0cm}p{\dimexpr\textwidth-5.0cm-4\tabcolsep\relax}@{}}
\toprule
 & \textbf{Side} & \textbf{LLM annotation} \\
\midrule

\multirow{2}{=}{1: Low degree of divergence \newline \textit{(Wikimatrix score 1.13)}}
 & A: \textsc{en} & Prince Hirotsune was chosen for this role, but remained in Kyoto. \\
 & B: \textsc{fr} & Le prince Hirotsune est choisi pour ce rôle mais reste à Kyoto. \\
\addlinespace

\multirow{2}{=}{2: Partial divergence \newline \textit{(Wikimatrix score 1.04)}}
 & A: \textsc{en} & Metro 2034 (Russian: \cyr{Метро} 2034) is a \difftok{\{\{novel\}\}} written by Russian author Dmitry Glukhovsky and is a sequel to his novel Metro 2033. \\
 & B: \textsc{it} & Metro 2034 (in russo: \cyr{Метро} 2034?) è un romanzo \difftok{\{\{di} \difftok{fantascienza} \difftok{post} \difftok{apocalittica\}\}} dello scrittore russo Dmitrij Gluchovskij \difftok{\{\{pubblicato} \difftok{nel} \difftok{2009\}\}}, sequel del romanzo Metro 2033. \\
\addlinespace

\multirow{2}{=}{3: High degree of divergence \newline \textit{(Wikimatrix score 1.03)}}
 & A: \textsc{en} & \difftok{\{\{Aswan} \difftok{and} \difftok{Luxor} \difftok{have} \difftok{the} \difftok{hottest} \difftok{summer} \difftok{days} \difftok{of} \difftok{any} \difftok{city} \difftok{in} \difftok{Egypt.\}\}} \\
 & B: \textsc{de} & Am populärsten ist Karkadeh in Ägypten in den heißen Sommermonaten um Luxor und Assuan. \\

\bottomrule
\end{tabular}

%% file: include/prompt_dsd.tex
\begin{promptbox}
Identify the spans in Input A that are semantically dissimilar to Input B. Surround each dissimilar span with the special markers \{\{ \}\}. Leave the rest of Input A unchanged. Do not rewrite, translate, or paraphrase Input A — only add markers.\\
If no span is dissimilar because the sentences are already semantically equivalent, respond with a single word: "pass".

Here are examples:

Example 1:\\
Input A (to be marked):\\
There was no reaction to the decision.

Input B:\\
There was international outrage for the decision.

Marked Input A:\\
There was \{\{no reaction\}\} to the decision.

Example 2:\\
Input A (to be marked):\\
Microorganisms have considerable size and can be seen with your eyes.

Input B:\\
Microorganisms are too small to be seen by the naked eye.

Marked Input A:\\
Microorganisms \{\{have considerable size\}\} and \{\{can be seen with your eyes\}\}.

Example 3:\\
Input A (to be marked):\\
It is way colder here than it used to be.

Input B:\\
It is much warmer here than it used to be.

Marked Input A:\\
It is \{\{way colder\}\} here than it used to be.

Example 4:\\
Input A (to be marked):\\
The deputy was urged to resign for his controversial comments.

Input B:\\
The deputy was urged to provide an immediate apology for his controversial comments.

Marked Input A:\\
The deputy was urged to \{\{resign\}\} for his controversial comments.

Now mark the following:

Input A (to be marked):\\
\promptvar{text\_a}

Input B:\\
\promptvar{text\_b}

Simply respond with Input A with dissimilar spans surrounded by \{\{ \}\}, or respond with the single word "pass" if no edit is necessary.
\end{promptbox}

%% file: include/prompt_xdsd.tex
\begin{promptbox}
Identify the spans in Input A that are semantically dissimilar to Input B. Surround each dissimilar span with the special markers \{\{ \}\}. Leave the rest of Input A unchanged. Do not rewrite, translate, or paraphrase Input A — only add markers.\\
If no span is dissimilar because the sentences are already semantically equivalent, respond with a single word: "pass".\\
Note that the two inputs might be in different languages. It is important to preserve the original language of Input A – mark spans in Input A only; do not translate.

Here are examples:

Example 1:\\
Input A (to be marked):\\
There was international outrage for the decision.

Input B:\\
Es gab keine Reaktion auf die Entscheidung.

Marked Input A:\\
There was \{\{international outrage\}\} for the decision.

Example 2:\\
Input A (to be marked):\\
Microorganisms are too small to be seen by the naked eye.

Input B:\\
Les micro-organismes ont une taille considérable et sont visibles à l'œil nu.

Marked Input A:\\
Microorganisms are \{\{too small\}\} to be seen \{\{by the naked eye\}\}.

Example 3:\\
Input A (to be marked):\\
It is much warmer here than it used to be.

Input B:\\
Qui fa molto più freddo di una volta.

Marked Input A:\\
It is \{\{much warmer\}\} here than it used to be.

Example 4:\\
Input A (to be marked):\\
The deputy was urged to provide an immediate apology for his controversial comments.

Input B:\\
The deputy was urged to resign for his controversial comments.

Marked Input A:\\
The deputy was urged to \{\{provide an immediate apology\}\} for his controversial comments.

Now mark the following:

Input A (to be marked):\\
\promptvar{text\_a}

Input B:\\
\promptvar{text\_b}

Simply respond with Input A with dissimilar spans surrounded by \{\{ \}\}, or respond with the single word "pass" if no edit is necessary.
\end{promptbox}

%% file: include/prompt_wikimatrix.tex
\begin{promptbox}
Identify the spans in Input A that are semantically dissimilar to Input B. Surround each dissimilar span with the special markers \{\{ \}\}. Leave the rest of Input A unchanged. Do not rewrite, translate, or paraphrase Input A — only add markers. Do not add any other explanations or comments.\\
Note that the two inputs might be in different languages. It is important to preserve the language of Input A – mark spans in Input A only; do not translate.

Here are examples:

Example 1:\\
Input A (to be marked):\\
Celtic defeated Everton 1–0 in the final, on 10 June 1938, with a goal from Johnny Crum in extra time.

Input B:\\
Celtic gewann das Endspiel durch ein Tor von Johnny Crum mit 1:0.

Marked Input A:\\
Celtic \{\{defeated Everton\}\} 1–0 in the final, \{\{on 10 June 1938\}\}, with a goal from Johnny Crum \{\{in extra time\}\}.

Example 2:\\
Input A (to be marked):\\
C'est la quatrième plus grande ville de Slovaquie avec une population de 81 114 habitants en 2015.

Input B:\\
It is the fourth-largest city of the province, with a population of 118,450.

Marked Input A:\\
C'est la quatrième plus grande ville de \{\{Slovaquie\}\} avec une population de \{\{81 114 habitants\}\} \{\{en 2015\}\}.

Example 3:\\
Input A (to be marked):\\
Si Elvis peut le faire, je peux le faire.

Input B:\\
If Elvis can do it, I can do it.

Marked Input A:\\
pass

Now mark the following:

Input A (to be marked):\\
\promptvar{text\_a}

Input B:\\
\promptvar{text\_b}

Simply respond with Input A with dissimilar spans surrounded by \{\{ \}\}, or respond with the single word "pass" if no edit is necessary.
\end{promptbox}

%% file: include/finetuning_hyperparams_selected.tex
\footnotesize
\begin{tabularx}{0.8\textwidth}{@{}Xlcrr@{}}
\toprule
\textbf{Model} & \textbf{Target} & \textbf{Learning rate} & \textbf{Epochs} & \textbf{Validation score} \\
\midrule
\textit{Without distillation} & & & &  \\[0.2em]
XLM-R-base & DSD/X-DSD & $2\!\times\!10^{-5}$ & 5 & 49.9 \\
mmBERT-small & DSD/X-DSD & $2\!\times\!10^{-5}$ & 20 & 53.3 \\
mmBERT-base & DSD/X-DSD & $2\!\times\!10^{-5}$ & 3 & 59.8 \\
mmBERT-small & SwissGov-RSD & $3\!\times\!10^{-5}$ & 10 & 36.3 \\
mmBERT-base & SwissGov-RSD & $2\!\times\!10^{-5}$ & 10 & 38.3 \\
\midrule
\textit{With prior distillation} & & & &  \\[0.2em]
XLM-R-base & DSD/X-DSD & $2\!\times\!10^{-5}$ & 10 & 55.4 \\
mmBERT-small & DSD/X-DSD & $2\!\times\!10^{-5}$ & 15 & 60.6 \\
mmBERT-base & DSD/X-DSD & $2\!\times\!10^{-5}$ & 2 & 65.4 \\
mmBERT-small & SwissGov-RSD & $5\!\times\!10^{-5}$ & 5 & 38.5 \\
mmBERT-base & SwissGov-RSD & $4\!\times\!10^{-5}$ & 3 & 40.4 \\
\bottomrule
\end{tabularx}

%% file: include/results_ablations.tex
\footnotesize
\begin{tabularx}{\textwidth}{@{}lYYY@{}}
\toprule
\textbf{System} & \textbf{DSD (\textsc{en}--\textsc{en})} & \textbf{X-DSD Avg.} & \textbf{SwissGov Avg.} \\
\midrule
mmBERT-small with distillation (SensiDiff) & 69.8 $\pm$ 5.2 & 57.3 $\pm$ 2.8 & \underline{37.3 $\pm$ 0.5} \\
– Distillation for 2 epochs instead of 1 epoch & 70.1 $\pm$ 5.4 & 57.9 $\pm$ 3.4 & 36.6 $\pm$ 0.4 \\
– Fine-tuning on just DSD \textsc{en}--\textsc{en} (no cross-lingual training data) & 70.7 $\pm$ 5.4 & \underline{58.9 $\pm$ 2.8} & -- \\
– Fine-tuning on DSD/X-DSD training data in 44 languages & 48.9 $\pm$ 5.5 & 39.1 $\pm$ 3.1 & -- \\[0.2em]
mmBERT-small without distillation (baseline) & 64.3 $\pm$ 5.7 & 48.1 $\pm$ 3.3 & 35.4 $\pm$ 0.5 \\
– Fine-tuning on just DSD \textsc{en}--\textsc{en} (no cross-lingual training data) & \underline{71.4 $\pm$ 5.1} & 44.8 $\pm$ 3.0 & -- \\
– Fine-tuning on DSD/X-DSD training data in 44 languages & 39.8 $\pm$ 6.2 & 38.5 $\pm$ 4.2 & -- \\
\midrule
mmBERT-base with distillation (SensiDiff) & \underline{77.8 $\pm$ 5.0} & \underline{66.5 $\pm$ 3.3} & \underline{37.9 $\pm$ 0.5} \\
– Distillation for 2 epochs instead of 1 epoch & 75.8 $\pm$ 4.7 & 64.0 $\pm$ 2.9 & 36.9 $\pm$ 0.4 \\
– Fine-tuning on just DSD \textsc{en}--\textsc{en} (no cross-lingual training data) & 76.3 $\pm$ 4.9 & 62.0 $\pm$ 2.9 & -- \\
– Fine-tuning on DSD/X-DSD training data in 44 languages & 68.0 $\pm$ 5.1 & 58.3 $\pm$ 3.5 & -- \\[0.2em]
mmBERT-base without distillation (baseline) & 68.4 $\pm$ 5.2 & 55.9 $\pm$ 3.1 & 37.3 $\pm$ 0.4 \\
– Fine-tuning on just DSD \textsc{en}--\textsc{en} (no cross-lingual training data) & 74.4 $\pm$ 5.0 & 53.7 $\pm$ 3.4 & -- \\
– Fine-tuning on DSD/X-DSD training data in 44 languages & 49.2 $\pm$ 5.4 & 43.8 $\pm$ 3.8 & -- \\
\bottomrule
\end{tabularx}

%% file: include/results_one_vs_two_sided.tex
\footnotesize
\begin{tabularx}{0.8\textwidth}{@{}lYYY@{}}
\toprule
\textbf{System} & \textbf{DSD (\textsc{en}--\textsc{en})} & \textbf{X-DSD Avg.} & \textbf{SwissGov Avg.} \\
\midrule
\textit{One-sided predictions} & & & \\[0.2em]
mmBERT-small & 64.3 $\pm$ 5.7 & 48.1 $\pm$ 3.3 & 35.4 $\pm$ 0.5 \\
– with prior distillation & 69.8 $\pm$ 5.2 & 57.3 $\pm$ 2.8 & 37.3 $\pm$ 0.5 \\[0.2em]
mmBERT-base & 68.4 $\pm$ 5.2 & 55.9 $\pm$ 3.1 & 37.3 $\pm$ 0.4 \\
– with prior distillation & \underline{77.8 $\pm$ 5.0} & \underline{66.5 $\pm$ 3.3} & \underline{37.9 $\pm$ 0.5} \\[0.4em]
\textit{Two-sided predictions} & & & \\[0.2em]
mmBERT-small & 61.5 $\pm$ 6.0 & 46.3 $\pm$ 3.4 & 34.1 $\pm$ 0.5 \\
– with prior distillation & 70.7 $\pm$ 5.4 & 58.4 $\pm$ 3.1 & 36.4 $\pm$ 0.4 \\[0.2em]
mmBERT-base & 73.8 $\pm$ 4.7 & 58.5 $\pm$ 3.2 & 34.9 $\pm$ 0.5 \\
– with prior distillation & 77.3 $\pm$ 4.5 & 65.1 $\pm$ 3.1 & 37.2 $\pm$ 0.5 \\
\bottomrule
\end{tabularx}

%% file: custom.bib
@inproceedings{wastl-etal-2026-scaling,
    title = "Scaling Unsupervised Word Alignment to Documents via Structural Constraints",
    author = "Wastl, Michelle  and
      Vamvas, Jannis  and
      Sennrich, Rico",
    editor = "Lee, Hung-Yi  and
      Dev, Sunipa  and
      Li, Junyi Jessy  and
      Elliott, Desmond",
    booktitle = "Proceedings of the 2026 Conference on Empirical Methods in Natural Language Processing",
    month = oct,
    year = "2026",
    address = "Budapest, Hungary",
    publisher = "Association for Computational Linguistics",
    url = "https://aclanthology.org/2026.emnlp-main.320/",
    doi = "10.18653/2026.emnlp-main.320",
    pages = "7419--7436",
    ISBN = "979-8-89176-459-0"
}

@inproceedings{lavie-etal-2025-findings,
    title = "Findings of the {WMT}25 Shared Task on Automated Translation Evaluation Systems: Linguistic Diversity is Challenging and References Still Help",
    author = "Lavie, Alon  and
      Hanneman, Greg  and
      Agrawal, Sweta  and
      Kanojia, Diptesh  and
      Lo, Chi-Kiu  and
      Zouhar, Vil{\'e}m  and
      Blain, Frederic  and
      Zerva, Chrysoula  and
      Avramidis, Eleftherios  and
      Deoghare, Sourabh  and
      Sindhujan, Archchana  and
      Wang, Jiayi  and
      Adelani, David Ifeoluwa  and
      Thompson, Brian  and
      Kocmi, Tom  and
      Freitag, Markus  and
      Deutsch, Daniel",
    editor = "Haddow, Barry  and
      Kocmi, Tom  and
      Koehn, Philipp  and
      Monz, Christof",
    booktitle = "Proceedings of the Tenth Conference on Machine Translation",
    month = nov,
    year = "2025",
    address = "Suzhou, China",
    publisher = "Association for Computational Linguistics",
    url = "https://aclanthology.org/2025.wmt-1.24/",
    doi = "10.18653/v1/2025.wmt-1.24",
    pages = "436--483",
    ISBN = "979-8-89176-341-8"
}

@inproceedings{deutsch-etal-2025-wmt24,
    title = "{WMT}24++: Expanding the Language Coverage of {WMT}24 to 55 Languages {\&} Dialects",
    author = "Deutsch, Daniel  and
      Briakou, Eleftheria  and
      Caswell, Isaac Rayburn  and
      Finkelstein, Mara  and
      Galor, Rebecca  and
      Juraska, Juraj  and
      Kovacs, Geza  and
      Lui, Alison  and
      Rei, Ricardo  and
      Riesa, Jason  and
      Rijhwani, Shruti  and
      Riley, Parker  and
      Salesky, Elizabeth  and
      Trabelsi, Firas  and
      Winkler, Stephanie  and
      Zhang, Biao  and
      Freitag, Markus",
    editor = "Che, Wanxiang  and
      Nabende, Joyce  and
      Shutova, Ekaterina  and
      Pilehvar, Mohammad Taher",
    booktitle = "Findings of the Association for Computational Linguistics: ACL 2025",
    month = jul,
    year = "2025",
    address = "Vienna, Austria",
    publisher = "Association for Computational Linguistics",
    url = "https://aclanthology.org/2025.findings-acl.634/",
    doi = "10.18653/v1/2025.findings-acl.634",
    pages = "12257--12284",
    ISBN = "979-8-89176-256-5"
}

@inproceedings{Joshi2020-mi,
    title = "The State and Fate of Linguistic Diversity and Inclusion in the {NLP} World",
    author = "Joshi, Pratik  and
      Santy, Sebastin  and
      Budhiraja, Amar  and
      Bali, Kalika  and
      Choudhury, Monojit",
    editor = "Jurafsky, Dan  and
      Chai, Joyce  and
      Schluter, Natalie  and
      Tetreault, Joel",
    booktitle = "Proceedings of the 58th Annual Meeting of the {A}ssociation for {C}omputational {L}inguistics",
    month = jul,
    year = "2020",
    address = "Online",
    publisher = "Association for Computational Linguistics",
    url = "https://aclanthology.org/2020.acl-main.560/",
    doi = "10.18653/v1/2020.acl-main.560",
    pages = "6282--6293"
}

@InProceedings{pmlr-v306-marone26a,
  title = {mm{BERT}: A Modern Multilingual Encoder with Annealed Language Learning},
  author = {Marone, Marc and Weller, Orion and Fleshman, William and Yang, Eugene and Lawrie, Dawn and Van Durme, Benjamin},
  booktitle = {Proceedings of the 43rd International Conference on Machine Learning},
  pages = {86768--86783},
  year = {2026},
  editor = {Zhang, Tong and Dudik, Miroslav and Jaggi, Martin and Agarwal, Alekh and Li, Sharon and Schuurmans, Dale and Zhu, Jerry and Berkenkamp, Felix and Dong, Hanze and Bietti, Alberto},
  volume = {306},
  series = {Proceedings of Machine Learning Research},
  month = {06--11 Jul},
  publisher = {PMLR},
  url = {https://proceedings.mlr.press/v306/marone26a.html}
}

@inproceedings{vamvas-sennrich-2023-towards,
    title = "Towards Unsupervised Recognition of Token-level Semantic Differences in Related Documents",
    author = "Vamvas, Jannis  and
      Sennrich, Rico",
    editor = "Bouamor, Houda  and
      Pino, Juan  and
      Bali, Kalika",
    booktitle = "Proceedings of the 2023 Conference on Empirical Methods in Natural Language Processing",
    month = dec,
    year = "2023",
    address = "Singapore",
    publisher = "Association for Computational Linguistics",
    url = "https://aclanthology.org/2023.emnlp-main.835/",
    doi = "10.18653/v1/2023.emnlp-main.835",
    pages = "13543--13552"
}

@inproceedings{wastl-etal-2026-swissgov,
    title = "{S}wiss{G}ov-{RSD}: A Human-annotated, Cross-lingual Benchmark for Token-level Recognition of Semantic Differences Between Related Documents",
    author = "Wastl, Michelle  and
      Vamvas, Jannis  and
      Sennrich, Rico",
    editor = "Liakata, Maria  and
      Moreira, Viviane P.  and
      Zhang, Jiajun  and
      Jurgens, David",
    booktitle = "Proceedings of the 64th Annual Meeting of the {A}ssociation for {C}omputational {L}inguistics (Volume 1: Long Papers)",
    month = jul,
    year = "2026",
    address = "San Diego, California, United States",
    publisher = "Association for Computational Linguistics",
    url = "https://aclanthology.org/2026.acl-long.1437/",
    doi = "10.18653/v1/2026.acl-long.1437",
    pages = "31134--31163",
    ISBN = "979-8-89176-390-6"
}

@inproceedings{lozano-etal-2026-explainable,
  title = {Explainable Semantic Textual Similarity via Dissimilar Span Detection},
  author = {Lozano, Diego Miguel and Dementieva, Daryna and Fraser, Alexander},
  booktitle = {Proceedings of the Fifteenth Language Resources and Evaluation Conference (LREC 2026)},
  month = {May},
  year = {2026},
  pages = {2190--2210},
  address = {Palma, Mallorca, Spain},
  publisher = {European Language Resources Association (ELRA)},
  editor = {Piperidis, Stelios and Bel, Núria and van den Heuvel, Henk and Ide, Nancy and Krek, Simon and Toral, Antonio},
  doi = {10.63317/4cewrdkiy6ph}
}

@inproceedings{wang-etal-2025-gpt,
    title = "{GPT}-{NER}: Named Entity Recognition via Large Language Models",
    author = "Wang, Shuhe  and
      Sun, Xiaofei  and
      Li, Xiaoya  and
      Ouyang, Rongbin  and
      Wu, Fei  and
      Zhang, Tianwei  and
      Li, Jiwei  and
      Wang, Guoyin  and
      Guo, Chen",
    editor = "Chiruzzo, Luis  and
      Ritter, Alan  and
      Wang, Lu",
    booktitle = "Findings of the Association for Computational Linguistics: NAACL 2025",
    month = apr,
    year = "2025",
    address = "Albuquerque, New Mexico",
    publisher = "Association for Computational Linguistics",
    url = "https://aclanthology.org/2025.findings-naacl.239/",
    doi = "10.18653/v1/2025.findings-naacl.239",
    pages = "4257--4275",
    ISBN = "979-8-89176-195-7"
}

@article{lopez-gazpio-et-al-ists-2017,
title = {Interpretable semantic textual similarity: Finding and explaining differences between sentences},
journal = {Knowledge-Based Systems},
volume = {119},
pages = {186-199},
year = {2017},
issn = {0950-7051},
doi = {https://doi.org/10.1016/j.knosys.2016.12.013},
url = {https://www.sciencedirect.com/science/article/pii/S095070511630507X},
author = {I. Lopez-Gazpio and M. Maritxalar and A. Gonzalez-Agirre and G. Rigau and L. Uria and E. Agirre},
}

@inproceedings{schwenk-etal-2021-wikimatrix,
    title = "{W}iki{M}atrix: Mining 135{M} Parallel Sentences in 1620 Language Pairs from {W}ikipedia",
    author = "Schwenk, Holger  and
      Chaudhary, Vishrav  and
      Sun, Shuo  and
      Gong, Hongyu  and
      Guzm{\'a}n, Francisco",
    editor = "Merlo, Paola  and
      Tiedemann, Jorg  and
      Tsarfaty, Reut",
    booktitle = "Proceedings of the 16th Conference of the European Chapter of the Association for Computational Linguistics: Main Volume",
    month = apr,
    year = "2021",
    address = "Online",
    publisher = "Association for Computational Linguistics",
    url = "https://aclanthology.org/2021.eacl-main.115/",
    doi = "10.18653/v1/2021.eacl-main.115",
    pages = "1351--1361"
}

@article{kreutzer-etal-2022-quality,
    title = "Quality at a Glance: An Audit of Web-Crawled Multilingual Datasets",
    author = {Kreutzer, Julia  and
      Caswell, Isaac  and
      Wang, Lisa  and
      Wahab, Ahsan  and
      van Esch, Daan  and
      Ulzii-Orshikh, Nasanbayar  and
      Tapo, Allahsera  and
      Subramani, Nishant  and
      Sokolov, Artem  and
      Sikasote, Claytone  and
      Setyawan, Monang  and
      Sarin, Supheakmungkol  and
      Samb, Sokhar  and
      Sagot, Beno{\^i}t  and
      Rivera, Clara  and
      Rios, Annette  and
      Papadimitriou, Isabel  and
      Osei, Salomey  and
      Suarez, Pedro Ortiz  and
      Orife, Iroro  and
      Ogueji, Kelechi  and
      Rubungo, Andre Niyongabo  and
      Nguyen, Toan Q.  and
      M{\"u}ller, Mathias  and
      M{\"u}ller, Andr{\'e}  and
      Muhammad, Shamsuddeen Hassan  and
      Muhammad, Nanda  and
      Mnyakeni, Ayanda  and
      Mirzakhalov, Jamshidbek  and
      Matangira, Tapiwanashe  and
      Leong, Colin  and
      Lawson, Nze  and
      Kudugunta, Sneha  and
      Jernite, Yacine  and
      Jenny, Mathias  and
      Firat, Orhan  and
      Dossou, Bonaventure F. P.  and
      Dlamini, Sakhile  and
      de Silva, Nisansa  and
      {\c{C}}abuk Ball{\i}, Sakine  and
      Biderman, Stella  and
      Battisti, Alessia  and
      Baruwa, Ahmed  and
      Bapna, Ankur  and
      Baljekar, Pallavi  and
      Azime, Israel Abebe  and
      Awokoya, Ayodele  and
      Ataman, Duygu  and
      Ahia, Orevaoghene  and
      Ahia, Oghenefego  and
      Agrawal, Sweta  and
      Adeyemi, Mofetoluwa},
    editor = "Roark, Brian  and
      Nenkova, Ani",
    journal = "Transactions of the Association for Computational Linguistics",
    volume = "10",
    year = "2022",
    address = "Cambridge, MA",
    publisher = "MIT Press",
    url = "https://aclanthology.org/2022.tacl-1.4/",
    doi = "10.1162/tacl_a_00447",
    pages = "50--72"
}

@inproceedings{athiwaratkun-etal-2020-augmented,
    title = "Augmented Natural Language for Generative Sequence Labeling",
    author = "Athiwaratkun, Ben  and
      Nogueira dos Santos, Cicero  and
      Krone, Jason  and
      Xiang, Bing",
    editor = "Webber, Bonnie  and
      Cohn, Trevor  and
      He, Yulan  and
      Liu, Yang",
    booktitle = "Proceedings of the 2020 Conference on Empirical Methods in Natural Language Processing (EMNLP)",
    month = nov,
    year = "2020",
    address = "Online",
    publisher = "Association for Computational Linguistics",
    url = "https://aclanthology.org/2020.emnlp-main.27/",
    doi = "10.18653/v1/2020.emnlp-main.27",
    pages = "375--385"
}

@misc{zhang2025qwen3embeddingadvancingtext,
      title={Qwen3 Embedding: Advancing Text Embedding and Reranking Through Foundation Models},
      author={Yanzhao Zhang and Mingxin Li and Dingkun Long and Xin Zhang and Huan Lin and Baosong Yang and Pengjun Xie and An Yang and Dayiheng Liu and Junyang Lin and Fei Huang and Jingren Zhou},
      year={2025},
      eprint={2506.05176},
      archivePrefix={arXiv},
      primaryClass={cs.CL},
      url={https://arxiv.org/abs/2506.05176},
}

@inproceedings{conneau-etal-2020-unsupervised,
    title = "Unsupervised Cross-lingual Representation Learning at Scale",
    author = "Conneau, Alexis  and
      Khandelwal, Kartikay  and
      Goyal, Naman  and
      Chaudhary, Vishrav  and
      Wenzek, Guillaume  and
      Guzm{\'a}n, Francisco  and
      Grave, Edouard  and
      Ott, Myle  and
      Zettlemoyer, Luke  and
      Stoyanov, Veselin",
    editor = "Jurafsky, Dan  and
      Chai, Joyce  and
      Schluter, Natalie  and
      Tetreault, Joel",
    booktitle = "Proceedings of the 58th Annual Meeting of the Association for Computational Linguistics",
    month = jul,
    year = "2020",
    address = "Online",
    publisher = "Association for Computational Linguistics",
    url = "https://aclanthology.org/2020.acl-main.747/",
    doi = "10.18653/v1/2020.acl-main.747",
    pages = "8440--8451"
}

@inproceedings{kargaran-etal-2023-glotlid,
    title = "{G}lot{LID}: Language Identification for Low-Resource Languages",
    author = "Kargaran, Amir Hossein  and
      Imani, Ayyoob  and
      Yvon, Fran{\c{c}}ois  and
      Schuetze, Hinrich",
    editor = "Bouamor, Houda  and
      Pino, Juan  and
      Bali, Kalika",
    booktitle = "Findings of the Association for Computational Linguistics: EMNLP 2023",
    month = dec,
    year = "2023",
    address = "Singapore",
    publisher = "Association for Computational Linguistics",
    url = "https://aclanthology.org/2023.findings-emnlp.410/",
    doi = "10.18653/v1/2023.findings-emnlp.410",
    pages = "6155--6218"
}

@misc{deepseekai2026deepseekv4highlyefficientmilliontoken,
      title={DeepSeek-V4: Towards Highly Efficient Million-Token Context Intelligence},
      author={DeepSeek-AI and Anyi Xu and Bangcai Lin and Bing Xue and Bingxuan Wang and Bingzheng Xu and Bochao Wu and Bowei Zhang and Chaofan Lin and Chen Dong and Chenchen Ling and Chengda Lu and Chenggang Zhao and Chengqi Deng and Chengyu Hou and Chenhao Xu and Chenze Shao and Chong Ruan and Conner Sun and Damai Dai and Daya Guo and Dejian Yang and Deli Chen and Donghao Li and Dongjie Ji and Erhang Li and Fang Wei and Fangyun Lin and Fangzhou Yuan and Feiyu Xia and Fucong Dai and Guangbo Hao and Guanting Chen and Guoai Cao and Guolai Meng and Guowei Li and Han Yu and Han Zhang and Hanwei Xu and Hao Li and Haofen Liang and Haoling Zhang and Haoming Luo and Haoran Wei and Haotian Yuan and Haowei Zhang and Haowen Luo and Haoyu Chen and Haozhe Ji and Hengqing Zhang and Honghui Ding and Hongxuan Tang and Huanqi Cao and Huazuo Gao and Hui Qu and Hui Zeng and J Yang and JQ Zhu and Jia Luo and Jia Song and Jia Yu and Jialiang Huang and Jialu Cai and Jian Liang and Jiangting Zhou and Jiasheng Ye and Jiashi Li and Jiaxin Xu and Jiewen Hu and Jieyu Yang and Jin Chen and Jin Yan and Jingchang Chen and Jingli Zhou and Jingting Xiang and Jingyang Yuan and Jingyuan Cheng and Jingzi Zhou and Jinhua Zhu and Jiping Yu and Joseph Sun and Jun Ran and Junguang Jiang and Junjie Qiu and Junlong Li and Junmin Zheng and Junxiao Song and Kai Dong and Kaige Gao and Kang Guan and Kexing Zhou and Kezhao Huang and Kuai Yu and Lean Wang and Lecong Zhang and Lei Wang and Leyi Xia and Li Zhang and Liang Zhao and Lihua Guo and Lingxiao Luo and Linwang Ma and Linyan Zhu and Litong Wang and Liyu Cai and Liyue Zhang and Longhao Chen and MS Di and MY Xu and Max Mei and Miaojun Wang and Mingchuan Zhang and Minghua Zhang and Minghui Tang and Mingming Li and Mingxu Zhou and Minmin Han and Ning Wang and Panpan Huang and Panpan Wang and Peixin Cong and Peiyi Wang and Peng Zhang and Qiancheng Wang and Qihao Zhu and Qingyang Li and Qinyu Chen and Qiushi Du and Qiwei Jiang and Rui Tian and Ruifan Xu and Ruijie Lu and Ruiling Xu and Ruiqi Ge and Ruisong Zhang and Ruizhe Pan and Runji Wang and Runqian Chen and Runqiu Yin and Runxin Xu and Ruomeng Shen and Ruoyu Zhang and Ruyi Chen and SH Liu and Shanghao Lu and Shangmian Sun and Shangyan Zhou and Shanhuang Chen and Shaofei Cai and Shaoheng Nie and Shaoqing Wu and Shaoyuan Chen and Shengding Hu and Shengyu Liu and Shiqiang Hu and Shirong Ma and Shiyu Wang and Shuiping Yu and Shunfeng Zhou and Shuting Pan and Shuying Yu and Songyang Zhou and Tao Ni and Tao Yun and Tian Jin and Tian Pei and Tian Ye and Tianle Lin and Tianran Ji and Tianyi Cui and Tianyuan Yue and Tingting Yu and Tun Wang and W Zhang and WL Xiao and Wangding Zeng and Wei An and Weilin Zhao and Wen Liu and Wenfeng Liang and Wenjie Pang and Wenjing Luo and Wenjing Yao and Wenjun Gao and Wenkai Yang and Wenlve Huang and Wenqing Hou and Wentao Zhang and Wenting Ma and Xi Gao and Xiang He and Xiangwen Wang and Xianzu Wang and Xiao Bi and Xiaodong Liu and Xiaohan Wang and Xiaokang Chen and Xiaokang Zhang and Xiaotao Nie and Xiaowen Sun and Xiaoxiang Wang and Xin Cheng and Xin Liu and Xin Xie and Xingchao Liu and Xingchen Liu and Xingkai Yu and Xingyou Li and Xinyu Yang and Xinyu Zhang and Xu Chen and Xuanyu Wang and Xuecheng Su and Xueyin Chen and Xuheng Lin and Xuwei Fu and YC Yan and YQ Wang and YW Ma and Yanfeng Luo and Yang Zhang and Yanhong Xu and Yanru Ma and Yanwen Huang and Yao Li and Yao Li and Yao Xu and Yao Zhao and Yaofeng Sun and Yaohui Wang and Yi Qian and Yi Shao and Yi Yu and Yichao Zhang and Yifan Ding and Yifan Shi and Yijia Wu and Yiliang Xiong and Yiling Ma and Ying He and Ying Tang and Ying Zhou and Yingjia Luo and Yinmin Zhong and Yishi Piao and Yisong Wang and Yixiang Zhang and Yixiao Chen and Yixuan Tan and Yixuan Wei and Yiyang Ma and Yiyuan Liu and Yonglun Yang and Yongqiang Guo and Yongtong Wu and Yu Wu and YuKun Li and Yuan Cheng and Yuan Ou and Yuanfan Xu and Yuanhao Li and Yuduan Wang and Yuehan Yang and Yuer Xu and Yuhan Wu and Yuhao Meng and Yuheng Zou and Yukun Zha and Yunfan Xiong and Yupeng Chen and Yuping Lin and Yuqian Cao and Yuqian Wang and Yushun Zhang and Yuting Yan and Yutong Lin and Yuxian Gu and Yuxiang Luo and Yuxiang You and Yuxuan Liu and Yuxuan Zhou and Yuyang Zhou and Yuzhen Huang and ZF Wu and Zehao Wang and Zehua Zhao and Zehui Ren and Zekai Zhang and Zhangli Sha and Zhe Fu and Zhe Ju and Zhean Xu and Zhenda Xie and Zhengyan Zhang and Zheren Gao and Zhewen Hao and Zhibin Gou and Zhicheng Ma and Zhigang Yan and Zhihong Shao and Zhixian Huang and Zhixuan Chen and Zhiyu Wu and Zhizhou Ren and Zhongyu Wu and Zhuoshu Li and Zhuping Zhang and Zian Xu and Zihao Wang and Zihua Qu and Zihui Gu and Zijia Zhu and Zilin Li and Zipeng Zhang and Ziwei Xie and Ziyi Gao and Ziyi Wan and Zizheng Pan and Zongqing Yao},
      year={2026},
      eprint={2606.19348},
      archivePrefix={arXiv},
      primaryClass={cs.CL},
      url={https://arxiv.org/abs/2606.19348},
}

@misc{gemmateam2026gemma4technicalreport,
      title={Gemma 4 Technical Report},
      author={{Gemma Team} and Sherif El Abd and Vaibhav Aggarwal and Robin Algayres and Alek Andreev and Olivier Bachem and Ian Ballantyne and Cormac Brick and Victor Cărbune and Michelle Casbon and Mayank Chaturvedi and Aditya Chawla and Victor Cotruta and Alice Coucke and Phil Culliton and Robert Dadashi and Lucas Dixon and Mohamed Elhawaty and Utku Evci and Clément Farabet and Johan Ferret and Filippo Galgani and Sertan Girgin and Jean-Bastien Grill and Maarten Grootendorst and Jiaxian Guo and Cassidy Hardin and Yanzhang He and Steven M. Hernandez and Omri Homburger and Léonard Hussenot and Juyeong Ji and Armand Joulin and Aishwarya Kamath and Parnian Kassraie and Olivier Lacombe and Preethi Lahoti and Gaël Liu and Gus Martins and Luciano Martins and Tatiana Matejovicova and Ramona Merhej and Nikola Momchev and Sneha Mondal and Ryan Mullins and Sindhu Raghuram Panyam and Shreya Pathak and Sarah Perrin and André Susano Pinto and Etienne Pot and Angéline Pouget and Alexandre Ramé and Sabela Ramos and Douglas Reid and David Rim and Morgane Rivière and Karsten Roth and Louis Rouillard and Omar Sanseviero and Pier Giuseppe Sessa and Shane Settle and Danila Sinopalnikov and Sara Smoot and Piotr Stanczyk and Andreas Steiner and Lawrence Stewart and Ilya Tolstikhin and Michael Tschannen and Anton Tsitsulin and Nino Vieillard and Renjie Wu and Pingmei Xu and Haichuan Yang and Edouard Yvinec and Biao Zhang and Li Zhang and Joe Zou and Nicolas Aagnes and Abdelrahman Abdelhamed and Jakub Adamek and Shivani Agrawal and Shubham Agrawal and Ibrahim Alabdulmohsin and Jean Baptiste Alayrac and Uri Alon and Chandramouli Amarnath and Ankesh Anand and Chrysovalantis Anastasiou and Setareh Ariafar and François-Xavier Aubet and Kyriakos Axiotis and Federico Barbero and Joelle Barral and Alexei Bendebury and Urs Bergmann and Stanley Bileschi and Kat Black and Mathieu Blondel and Sebastian Borgeaud and Arthur Bražinskas and Ryan Burnell and Robert Busa-Fekete and Mu Cai and Daniele Calandriello and Glenn Cameron and Charlotte Caucheteux and Rahma Chaabouni and Garima Chadha and Jetha Chan and Blake Jianhang Chen and Jesse Chen and Lin Chen and Xu Chen and Derek Cheng and Tzu-hsiang Chien and Nikolai Chinaev and Yi Chou and Zhaohui Chu and Benjamin Coleman and Pooja Consul and Sam Conway-Rahman and Scott Crowell and Dylan Cutler and Vivek Dani and Samira Daruki and Anil Das and Daniel Deutsch and Nishanth Dikkala and Li Ding and Qiuhan Ding and Shenil Dodhia and Konstantin Donhauser and Tulsee Doshi and Anca Dragan and Alex Druinsky and Sahil Dua and Zoltan Egyed and Danielle Eisenbud and Daniel Eppens and Cindy Fan and Bahare Fatemi and Yassir Fathullah and Vlad Feinberg and Milen Ferev and Sebastian Flennerhag and Takumi Fujimoto and João Gabriel Oliveira and Isaac Galatzer-Levy and João Gante and Simon Geisler and Soham Ghosal and Antonious M. Girgis and Tamara von Glehn and Alec Go and Alhaad Gokhale and Alex Grills and Yiming Gu and Mayank Gupta and Pramod Gupta and Guru Guruganesh and Raia Hadsell and Hamza Harkous and Jitendra Harlalka and Demis Hassabis and Anja Hauth and Joe Heyward and Arian Hosseini and Chih-Yang Hsia and I-Hung Hsu and Xiaopeng Huang and Yangsibo Huang and Kevin Hui and Adrian Hutter and Te I and Fotis Iliopoulos and Advait Jain and Ganesh Jawahar and Ziwei Ji and Qilin Jin and Melvin Johnson and Kandarp Joshi and Arun Kandoor and Wang-Cheng Kang and Koray Kavukcuoglu and Mehran Kazemi and Kathleen Kenealy and Amr Khalifa and Phoebe Kirk and Ivan Korotkov and Suraj Kothawade and Vitaly Kovalev and Neel Kovelamudi and Adam Kraft and Ravin Kumar and Vivek Kumar and Harish Kuppam and Justin Lannin and Chen-Yu Lee and Seungji Lee and Dmitry Lepikhin and Alon Levkovitch and Dongdong Li and Qiujia Li and Valentin Liévin and Ethan Lin and Ziqian Lin and Casper Liu and Tianlin Liu and Tianqi Liu and Xin Liu and Ivan Lobov and Mayank Lunayach and Min Ma and Gagan Madan and Andrii Maksai and Eric Malmi and Michal Matuszak and Daniel McDuff and Gaurav Menghani and Maciej Mikuła and Daniil Mirylenka and Karolis Misiunas and Vedant Misra and Andreea Mitran and Kareem Mohamed and Maksim Mukha and Eric Noland and James O'Donnell and Brendan O'Donoghue and Kate Olszewska and Bernett Orlando and Wanqiong Pan and Rina Panigrahy and Unnati Parekh and Nicolas Perez-Nieves and Chunjong Park and Eric Paskie and Liqian Peng and Bryce Petrini and Slav Petrov and Jonas Pfeiffer and Bilal Piot and Martyna Plomecka and Siim Poder and Octavio Ponce and Arijit Pramanik and David Racz and Anish Rajan and Michelle Ramanovich and Anand Rao and Marvin Ritter and Vitor Rodrigues and Evan Rosen and Mikołaj Rybiński and Noveen Sachdeva and Michaël E. Sander and Rohit Sathyanarayana and Sagar Savla and Samuel Schmidgall and Tal Schuster and George Scrivener and Benoit Seguin and Andrew Sellergren and Aliaksei Severyn and Izhak Shafran and Dhruv Shah and Bobak Shahriari and Yuan Shangguan and Ashish Shenoy and Pradeep Shenoy and Rakesh Shivanna and Pauline Sho and Lucas Spangher and Wojciech Stokowiec and Tim Strother and Yao Su and Yinghao Sun and Mukund Sundararajan and Andrea Tacchetti and Mor Hazan Taege and Pouya Tafti and Jean Tarbouriech and Chetan Tekur and Shantanu Thakoor and Rahul Thapa and Madeleine Traverse and Lenart Treven and Tao Tu and Chien Te Tung and Çağlar Ünlü and Petar Veličković and Malini Pooni Venkat and Sagar Gubbi Venkatesh and Vidya Venkiteswaran and Francesco Visin and Alex Vitvitskyi and Kiran Vodrahalli and Weiyi Wang and Xin Wang and Tris Warkentin and Jan Wassenberg and John Wieting and Cindy Wu and Lechao Xiao and Hao Xu and Yuhui Xu and Fuzhao Xue and Arun Yadav and Jun Yan and Antoine Yang and Lin Yang and Ming-Hsuan Yang and Ziyu Ying and Jae Hyeon Yoo and Morteza Zadimoghaddam and Sajjad Zafar and Fred Zhang and Jiageng Zhang and Jianyi Zhang and Xiaofan Zhang and Chao Zhao and David Zhou and Chen Zou},
      year={2026},
      eprint={2607.02770},
      archivePrefix={arXiv},
      primaryClass={cs.CL},
      url={https://arxiv.org/abs/2607.02770},
}

@misc{openai2026gpt56terra,
  author = {{OpenAI}},
  title  = {{GPT-5.6 System Card}},
  year   = {2026},
  url    = {https://deploymentsafety.openai.com/gpt-5-6/gpt-5-6.pdf}
}

@misc{deepmind2026gemini36flash,
  author = {{Google DeepMind}},
  title  = {{Gemini 3.6 Flash Model Card}},
  year   = {2026},
  url    = {https://deepmind.google/models/model-cards/gemini-3-6-flash/}
}

@inproceedings{rodriguez-etal-2024-x,
    title = "{X}-{PARADE}: Cross-Lingual Textual Entailment and Information Divergence across Paragraphs",
    author = "Rodriguez, Juan  and
      Erk, Katrin  and
      Durrett, Greg",
    editor = "Duh, Kevin  and
      Gomez, Helena  and
      Bethard, Steven",
    booktitle = "Proceedings of the 2024 Conference of the North American Chapter of the Association for Computational Linguistics: Human Language Technologies (Volume 1: Long Papers)",
    month = jun,
    year = "2024",
    address = "Mexico City, Mexico",
    publisher = "Association for Computational Linguistics",
    url = "https://aclanthology.org/2024.naacl-long.66/",
    doi = "10.18653/v1/2024.naacl-long.66",
    pages = "1198--1222"
}

@inproceedings{briakou-carpuat-2020-detecting,
    title = "{D}etecting {F}ine-{G}rained {C}ross-{L}ingual {S}emantic {D}ivergences without {S}upervision by {L}earning to {R}ank",
    author = "Briakou, Eleftheria  and
      Carpuat, Marine",
    editor = "Webber, Bonnie  and
      Cohn, Trevor  and
      He, Yulan  and
      Liu, Yang",
    booktitle = "Proceedings of the 2020 Conference on Empirical Methods in Natural Language Processing (EMNLP)",
    month = nov,
    year = "2020",
    address = "Online",
    publisher = "Association for Computational Linguistics",
    url = "https://aclanthology.org/2020.emnlp-main.121/",
    doi = "10.18653/v1/2020.emnlp-main.121",
    pages = "1563--1580"
}

@inproceedings{juraska-etal-2025-metricx,
    title = "{M}etric{X}-25 and {G}em{S}pan{E}val: {G}oogle {T}ranslate Submissions to the {WMT}25 Evaluation Shared Task",
    author = "Juraska, Juraj  and
      Domhan, Tobias  and
      Finkelstein, Mara  and
      Nakagawa, Tetsuji  and
      Kovacs, Geza  and
      Deutsch, Daniel  and
      Wang, Pidong  and
      Freitag, Markus",
    editor = "Haddow, Barry  and
      Kocmi, Tom  and
      Koehn, Philipp  and
      Monz, Christof",
    booktitle = "Proceedings of the Tenth Conference on Machine Translation",
    month = nov,
    year = "2025",
    address = "Suzhou, China",
    publisher = "Association for Computational Linguistics",
    url = "https://aclanthology.org/2025.wmt-1.70/",
    doi = "10.18653/v1/2025.wmt-1.70",
    pages = "957--968",
    ISBN = "979-8-89176-341-8"
}

@inproceedings{yeom-etal-2025-tagged,
    title = "Tagged Span Annotation for Detecting Translation Errors in Reasoning {LLM}s",
    author = "Yeom, Taemin  and
      Ryu, Yonghyun  and
      Choi, Yoonjung  and
      Bak, Jinyeong",
    editor = "Haddow, Barry  and
      Kocmi, Tom  and
      Koehn, Philipp  and
      Monz, Christof",
    booktitle = "Proceedings of the Tenth Conference on Machine Translation",
    month = nov,
    year = "2025",
    address = "Suzhou, China",
    publisher = "Association for Computational Linguistics",
    url = "https://aclanthology.org/2025.wmt-1.62/",
    doi = "10.18653/v1/2025.wmt-1.62",
    pages = "878--886",
    ISBN = "979-8-89176-341-8"
}

@inproceedings{kocmi-federmann-2023-gemba,
    title = "{GEMBA}-{MQM}: Detecting Translation Quality Error Spans with {GPT}-4",
    author = "Kocmi, Tom  and
      Federmann, Christian",
    editor = "Koehn, Philipp  and
      Haddow, Barry  and
      Kocmi, Tom  and
      Monz, Christof",
    booktitle = "Proceedings of the Eighth Conference on Machine Translation",
    month = dec,
    year = "2023",
    address = "Singapore",
    publisher = "Association for Computational Linguistics",
    url = "https://aclanthology.org/2023.wmt-1.64/",
    doi = "10.18653/v1/2023.wmt-1.64",
    pages = "768--775"
}

@inproceedings{fernandes-etal-2023-devil,
    title = "The Devil Is in the Errors: Leveraging Large Language Models for Fine-grained Machine Translation Evaluation",
    author = "Fernandes, Patrick  and
      Deutsch, Daniel  and
      Finkelstein, Mara  and
      Riley, Parker  and
      Martins, Andr{\'e}  and
      Neubig, Graham  and
      Garg, Ankush  and
      Clark, Jonathan  and
      Freitag, Markus  and
      Firat, Orhan",
    editor = "Koehn, Philipp  and
      Haddow, Barry  and
      Kocmi, Tom  and
      Monz, Christof",
    booktitle = "Proceedings of the Eighth Conference on Machine Translation",
    month = dec,
    year = "2023",
    address = "Singapore",
    publisher = "Association for Computational Linguistics",
    url = "https://aclanthology.org/2023.wmt-1.100/",
    doi = "10.18653/v1/2023.wmt-1.100",
    pages = "1066--1083"
}

@article{guerreiro-etal-2024-xcomet,
    title = "x{COMET}: Transparent Machine Translation Evaluation through Fine-grained Error Detection",
    author = "Guerreiro, Nuno M.  and
      Rei, Ricardo  and
      van Stigt, Daan  and
      Coheur, Luisa  and
      Colombo, Pierre  and
      Martins, Andr{\'e} F. T.",
    journal = "Transactions of the Association for Computational Linguistics",
    volume = "12",
    year = "2024",
    address = "Cambridge, MA",
    publisher = "MIT Press",
    url = "https://aclanthology.org/2024.tacl-1.54/",
    doi = "10.1162/tacl_a_00683",
    pages = "979--995"
}

@inproceedings{almaghout-etal-2026-large,
    title = "Large Language Models for Machine Translation Quality Annotation: Humans and Models Are Both Challenged",
    author = "Almaghout, Hala  and
      Federmann, Christian  and
      Gao, Qin",
    editor = "Lee, Hung-Yi  and
      Dev, Sunipa  and
      Li, Jessy  and
      Elliott, Desmond",
    booktitle = "Findings of the {A}ssociation for {C}omputational {L}inguistics: {EMNLP} 2026",
    month = oct,
    year = "2026",
    address = "Budapest, Hungary",
    publisher = "Association for Computational Linguistics",
    url = "https://aclanthology.org/2026.findings-emnlp.577/",
    doi = "10.18653/2026.findings-emnlp.577",
    pages = "12167--12184",
    ISBN = "979-8-89176-462-0"
}
